\documentclass[letterpaper, 10 pt, journal, twoside]{IEEEtran}

\usepackage{amsmath}
\usepackage{amssymb}

\usepackage{graphicx}
\usepackage{booktabs}
\usepackage{multirow}
\usepackage{makecell}
\usepackage{threeparttable}
\usepackage{algorithm}
\usepackage{algorithmic}
\usepackage{microtype}

\usepackage{hyperref}

\title{
Cone-LIO: Cone Casting for Dynamic Point Removal in LiDAR-Inertial Odometry in Urban Environments
}

\AtBeginDocument{%
  \setlength{\abovedisplayskip}{2pt plus 1pt minus 1pt}%
  \setlength{\belowdisplayskip}{2pt plus 1pt minus 1pt}%
  \setlength{\abovedisplayshortskip}{1pt plus 1pt minus 1pt}%
  \setlength{\belowdisplayshortskip}{1pt plus 1pt minus 1pt}%
}
\makeatletter\def\@IEEEfigurecaptionsepspace{\vskip-3pt\relax}\makeatother

\begin{document}
\bstctlcite{IEEEexample:BSTcontrol}

\author{Yunfei Wan$^{1}$, Jianheng Liu$^{1}$, Chunran Zheng$^{1}$, Jiarong Lin$^{2}$ and Fu Zhang$^{1}$%
\thanks{Manuscript received: July, 29, 2026; Revised October, 28, 2026; Accepted November, 21, 2026. This paper was recommended for publication by Editor Ayoung Kim upon evaluation of the Associate Editor and Reviewers comments. \textit{(Corresponding authors: Jiarong Lin; Fu Zhang.)}}%
\thanks{$^{1}$The authors are with the Mechatronics and Robotic Systems (MaRS) Laboratory, Department of Mechanical Engineering, The University of Hong Kong, Hong Kong SAR, China. {\tt\footnotesize alexwan@connect.hku.hk; jianheng@connect.hku.hk; zhengcr@connect.hku.hk; fuzhang@hku.hk}}%
\thanks{$^{2}$Jiarong Lin is with the Institute of Unmanned Systems, Beihang University, Beijing, China (e-mail: zivlin@buaa.edu.cn).}
\thanks{Digital Object Identifier (DOI): see top of this page.}}
\markboth{IEEE Robotics and Automation Letters. Preprint Version. Accepted November, 2026}{Wan \MakeLowercase{\textit{et al.}}: Cone-LIO: Cone Casting for Dynamic Point Removal in LIO in Urban Environments}
\maketitle

\begin{abstract}
\looseness=-1
In this paper, we propose Cone-LIO, a LiDAR-Inertial Odometry (LIO) that is robust in dynamic urban environments, where conventional systems based on the static-environment assumption often fail.
We detect and remove dynamic points before pose estimation to stabilize the system.
A point is dynamic if it lies in a voxel previously observed as free, and a voxel's ``free'' status is determined by emitted LiDAR beams: if a LiDAR beam penetrates a voxel, we regard the voxel as free.
We exploit the physical properties of LiDAR beams (e.g., divergence angle), casting LiDAR beam cones (i.e., Cone Casting) to identify more free voxels than Ray Casting, thus detecting and deleting more dynamic points, enabling more robust pose estimation.
To run Cone Casting in real-time, we propose a novel Splatting-Casting-Splatting method.
It first splats LiDAR elliptical hits to a virtual image plane to obtain cone footprints, then casts rays into the map, marks traversed coarse voxels and finally splats fine voxels in the coarse voxels to the same virtual image plane.
Voxels that project inside the cone footprints and lie in front of the hit are regarded as free in the current LiDAR scan.
We further propose Cone Inflation (i.e., inflating the LiDAR hit region) to protect static points from being falsely removed as dynamic, by exploiting information from the cone's geometry and the Voxel Map.
Extensive experiments on three urban datasets with four LiDAR types show that Cone-LIO is among the most accurate of the compared LIO methods while running in real time.
The code will be open-sourced at https://github.com/hku-mars/Cone-LIO.
\end{abstract}

\suppressfloats[t]
\begin{figure}[t]
    \centering
    \includegraphics[width=0.75\linewidth]{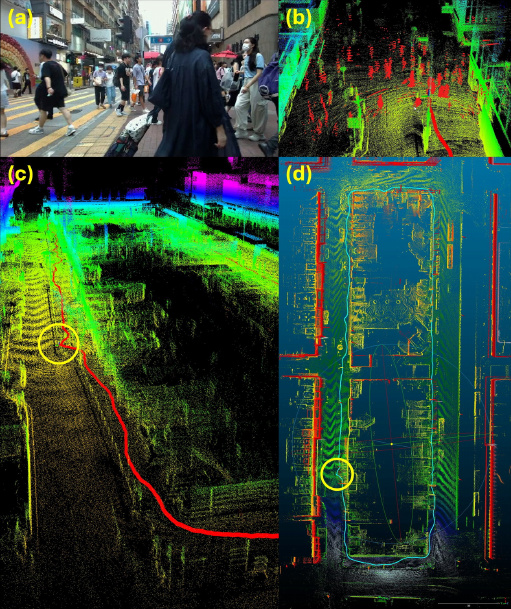}
    \caption{
        Cone-LIO on the ``MongKok\_1'' sequence of HK-MEMS.
        (a) The environment. It is for visualization only.
        (b) Dynamic points detected and removed at the time of (a), in red.
        (c), (d) After traversing hundreds of meters in this extreme dynamic environment, Cone-LIO returns to its starting point (yellow circle) with a 4.6 cm start-to-end error.
        }
    \label{fig:cover}
\end{figure}

\section{INTRODUCTION}
\IEEEPARstart{O}{dometry}, the front end of simultaneous localization and mapping (SLAM) in robotics, provides the poses the rest of SLAM builds on.
Recently, multi-modal sensor-fusion-based odometry is gaining attention.
LiDAR-Inertial and LiDAR-Inertial-Visual odometry have been pushed toward complex scenes \cite{UrbanNav,HeLiPR} and UAV platforms \cite{AEOS}.
State-of-the-art systems such as FAST-LIO2 \cite{FAST-LIO2} and FAST-LIVO2 \cite{fast_livo2} register every frame against a map under the static-world assumption, while the real world is dynamic.
In dynamic environments, they indiscriminately incorporate information (e.g., LiDAR points or image patches) of dynamic objects into the map, contaminating incoming pose estimation, resulting in sub-optimal pose accuracy.

\looseness=-1
To mitigate dynamic objects' interference, image-domain methods use detection networks \cite{dyn_VINS}, epipolar geometry \cite{DS-SLAM} or reprojection depth error \cite{Dyna-SLAM}, and LiDAR-domain methods use neural networks \cite{MapMOS}, the occlusion principle \cite{M-Detector} or Ray Casting.

In the LiDAR domain, however, numerous dynamic object removal methods regard LiDAR beams as ideal rays, whereas real beams are cones.
The ray approximation is acceptable at near range, but at longer distances cones cover significantly more space than rays, so ray-based methods overlook extensive free regions and remove too few dynamic points.

In this work, we propose Cone-LIO, a LiDAR-Inertial Odometry built on the LiDAR-Inertial pipeline of FAST-LIVO2 that robustly operates in dynamic environments.
We regard LiDAR beams as cones and cast them to discover more free space missed by Ray Casting, thus identifying more dynamic points.
Since measurement noise and pose error can cause static regions to be wrongly marked as free, we further propose Cone Inflation.
In summary, our contributions are:
  \begin{enumerate}
        \item An efficient Cone Casting method that brings cone-based free-space reasoning, previously used offline for change detection, into online odometry. It models LiDAR beams as cones to identify more free regions than Ray Casting, while maintaining real-time performance.
        \item A Cone Inflation method to protect static points from being falsely deleted as dynamic by inflating LiDAR hit areas based on the map's and the cone's geometry clues.
        \item A LiDAR-Inertial Odometry (LIO) system that is compatible with different types of LiDARs and operates robustly in dynamic urban environments, with accuracy among the state-of-the-art LIO methods.
  \end{enumerate}

Since FAST-LIVO2 also fuses visual information, we further carry our removal to its visual pipeline as an extension (Sec.~\ref{sec:visual_removal}).
However, it brings no consistent accuracy gain, and is not among our contributions.

\section{RELATED WORK}
\label{sec:related_work}

\subsection{Learning-based Methods}
In the LiDAR domain, networks detect dynamic objects with learned bounding boxes, e.g., via VoxelNet \cite{lidar_uav_object_detection}, or segment moving points: MF-MOS \cite{MF-MOS} combines motion from residual maps with semantics from range images, CV-MOS \cite{CV-MOS} adds a bird's-eye-view branch, StreamMOS \cite{StreamMOS} adds short- and long-term memory for time-consistent predictions, MapMOS \cite{MapMOS} fuses the per-point predictions of a spatio-temporal Convolutional Neural Network (CNN) into volumetric beliefs against an accumulated local map, and MambaMOS \cite{MambaMOS} replaces its 4D CNN with a state space model.
These methods require extensive data and training, and their inference time is a concern for online odometry; model-based methods are more efficient and training-free.

\subsection{Model-based Methods}
Dynamic-LIO \cite{dynamic-lio} assumes dynamic objects are above the ground: it segments the ground, then finds dynamic points among the rest by point-label consistency and neighbor counts.
STATIC-LIO \cite{STATIC-LIO} also segments the terrain first, then labels a non-ground point as dynamic when the share of its nearest neighbors that come from the current scan, rather than from a sliding-window static submap, exceeds a threshold.
BTSA \cite{BTSA} calculates 4D (3D space + time) normals for points and couples dynamic point detection with pose estimation inside their novel dynamic-aware Iterative Closest Point (ICP).
Fang et al. \cite{Fang2024} segment objects in a curved-voxel occupancy descriptor and track their occupancy between consecutive scans to remove moving objects.
Their descriptor is sensor-centered and compared between consecutive scans, whereas Occupancy Map is world-fixed and accumulates free and occupied evidence per voxel over all scans.
Another category builds on the visibility principle, comparing the current scan against history:
\cite{mapless_dynamic_object_detection} compares the current scan with historical reference scans by error metrics, and RF-LIO \cite{RF-LIO} compares multi-resolution depth images of the submap and the scan.
M-Detector \cite{M-Detector} labels a point dynamic if it passes any of three occlusion tests (perpendicular, away and approaching motion).
CC-MLS \cite{CC-MLS} couples a visibility-based moving-object removal module with LiDAR-inertial odometry in two passes, the second of which runs on the static points only.

Casting-based methods cast rays from the sensor to the LiDAR points, regard the traversed region as free, and label incoming points in free regions as dynamic.
DUFOMap \cite{DUFOMap} adopts this principle for dynamic point removal and Dynablox \cite{Dynablox} applies it online and incrementally, while \cite{Underwood2013}, \cite{Xiao2013} and \cite{Xiao2015} apply the same free-space reasoning to identify changes between scans.
Notably, these three methods also regard LiDAR beams as cones instead of rays.
Both \cite{Xiao2013} and \cite{Xiao2015} use a soft occupancy field to model a cone while \cite{Xiao2015} further proposes a bounding prism to clip the cone volume.
\cite{Underwood2013} projects the cone on an equirectangular depth map, then uses a circular region on the map to approximate the cone's footprint, regardless of the distortion between the equator and poles on that map.
However, all three only compare pairs of scans offline.
In contrast, we make cone-based free-space reasoning efficient enough for online use and incorporate the occupancy information into a persistent map, enabling dynamic point identification in an odometry system.
Moreover, our method projects LiDAR cones onto a planar virtual image to obtain each footprint as an exact ellipse (unlike the approximation in \cite{Underwood2013}) with per-pixel depth, where cone's emit direction and surface incidence only reparameterize the ellipse rather than distorting it.
\looseness=-1
Built on the same casting principle, our Cone Casting recognizes substantially more free regions than Ray Casting (e.g., DUFOMap).

\section{PRELIMINARIES}
\begin{figure}[h]
    \centering
    \includegraphics[width=1.0\linewidth]{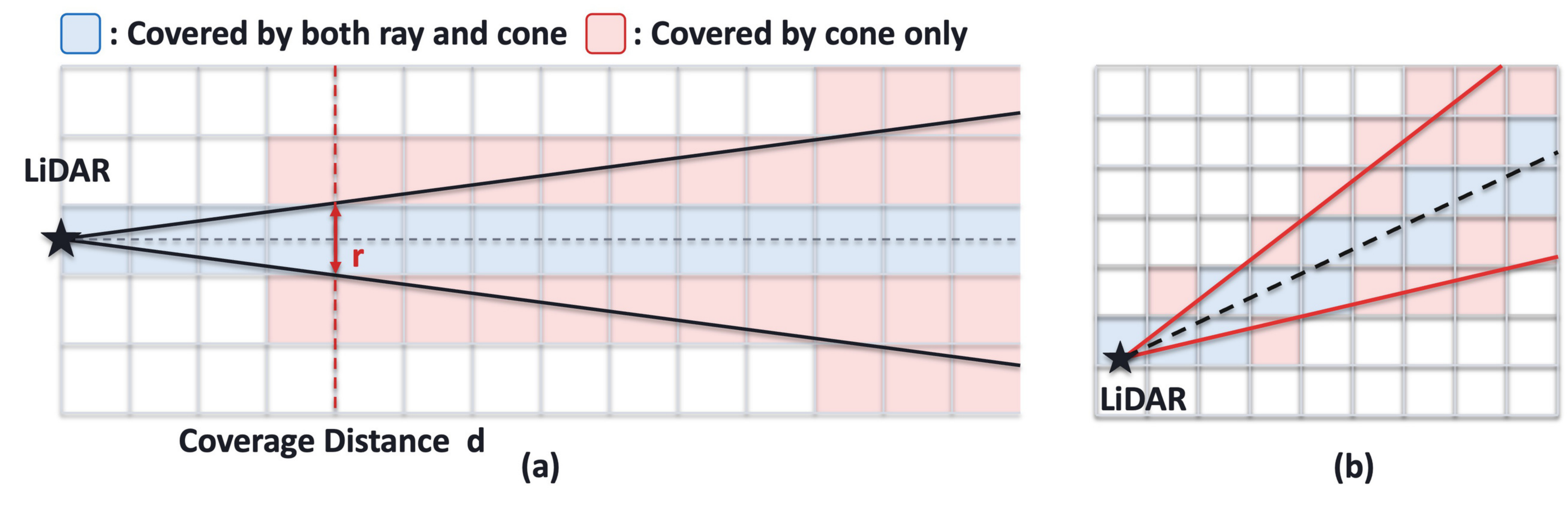}
    \caption{Coverage Distance and Coverage Percentage. (a) At the Coverage Distance $d$, the beam's conical span equals the voxel edge length $r$; red: voxels covered by Cone Casting but missed by Ray Casting. (b) A more general case.}
    \label{fig:coverage_distance_n_coverage_percentage}
\end{figure}
\begin{table}[ht]
    \vspace{5.2pt}
    \centering
    \caption{Ray Casting Under-Samples the Voxels Swept by Cone Casting Across Common LiDARs}
    \label{tab:beam_divergence}
    \vspace{-3.5pt}
    \resizebox{\columnwidth}{!}{%
    \begin{threeparttable}
    \renewcommand{\arraystretch}{0.95}
    \begin{tabular}{cccc}
        \toprule
        \textbf{LiDAR Model} & \textbf{Beam Divergence ($^\circ$)} & \textbf{Coverage Distance (m)} & \textbf{Coverage Percentage} \\
        \midrule

        {Livox AVIA}
        & {${0.03}^\circ(H) \times {0.28}^\circ(V)$}
        & $20.462$ & $30.733\%$
        \\
        \midrule

        {Velodyne HDL-32E}
        & {${0.18}^\circ(H) \times {0.07}^\circ(V)$}
        & $31.830$ & $32.743\%$
        \\
        \midrule

        {Ouster OS2-128}
        & {${0.09}^\circ(H) \times {0.09}^\circ(V)$}
        & 63.661 & $42.839\%$
        \\
        \bottomrule
    \end{tabular}
    \begin{tablenotes}[flushleft]\footnotesize
        \item \textbf{Beam Divergence}: the divergence angle of a LiDAR beam. The horizontal (H) and vertical (V) divergence angles may differ for anisotropic LiDAR beams.
        \item \textbf{Coverage Distance}: the distance at which the beam's lateral diameter reaches one voxel edge length $r$. Here, $r$ is $0.1$\,m, the casting distance (beam length) is $100$\,m.
    \end{tablenotes}
    \end{threeparttable}%
    }
\end{table}

To show why LiDAR beams must be modeled as cones rather than rays, we take the beam divergence angles of common LiDARs from their datasheets and compute two measures.
The Coverage Distance is the distance at which the beam's lateral diameter reaches one voxel edge length $r$ (Fig. \ref{fig:coverage_distance_n_coverage_percentage}(a)).
For an anisotropic beam, we use the larger divergence angle to calculate the distance.
The Coverage Percentage is the number of voxels traversed by Ray Casting divided by the number of voxels covered by Cone Casting.
For Ray Casting, we use the 3D Digital Differential Analyzer (3D-DDA) \cite{3D-DDA} algorithm.
For Cone Casting, we use an offline Monte-Carlo based method:
in each trial, we uniformly sample the LiDAR position and beam direction and count the voxels traversed by the ray; for the cone, we examine every voxel in its axis-aligned bounding box (AABB) and regard it as covered if it intersects the cone, i.e., once any point sampled in it with a step $s$ ($s \ll r$) falls inside the cone.
This intersection test is too heavy for online use; our online method (Sec.~\ref{sec:cone_casting}) tests voxel centers instead, trading some coverage for real-time performance.
The Coverage Percentage depends on $r$: it approaches $100\%$ when $r$ is much larger than the beam's conical span and falls toward zero as $r$ approaches zero.
Table~\ref{tab:beam_divergence} uses $r = 0.1$\,m, the resolution of our Occupancy Map.

Table~\ref{tab:beam_divergence} shows that Ray Casting misses a non-negligible share of the voxels even for the smallest beam divergence (Ouster OS2-128), so modeling beams as cones is crucial.
\section{Splatting-Casting-Splatting for Real-time Cone Casting}
\subsection{Overview}
\label{sec:cone_casting}
Approximating a cone by Ray Casting along several directions within it leaves angular gaps between the rays, which miss voxels the cone intersects.
We instead test the voxels in space.
Testing one voxel center against one cone is analytic and fast, but a scan has thousands of cones and millions of voxels, and comparing every voxel with every cone has a prohibitive $O(n \times m)$ complexity (for $n$ voxels and $m$ cones), which is infeasible online.
\begin{figure}[htb]
    \centering
    \includegraphics[width=0.85\linewidth]{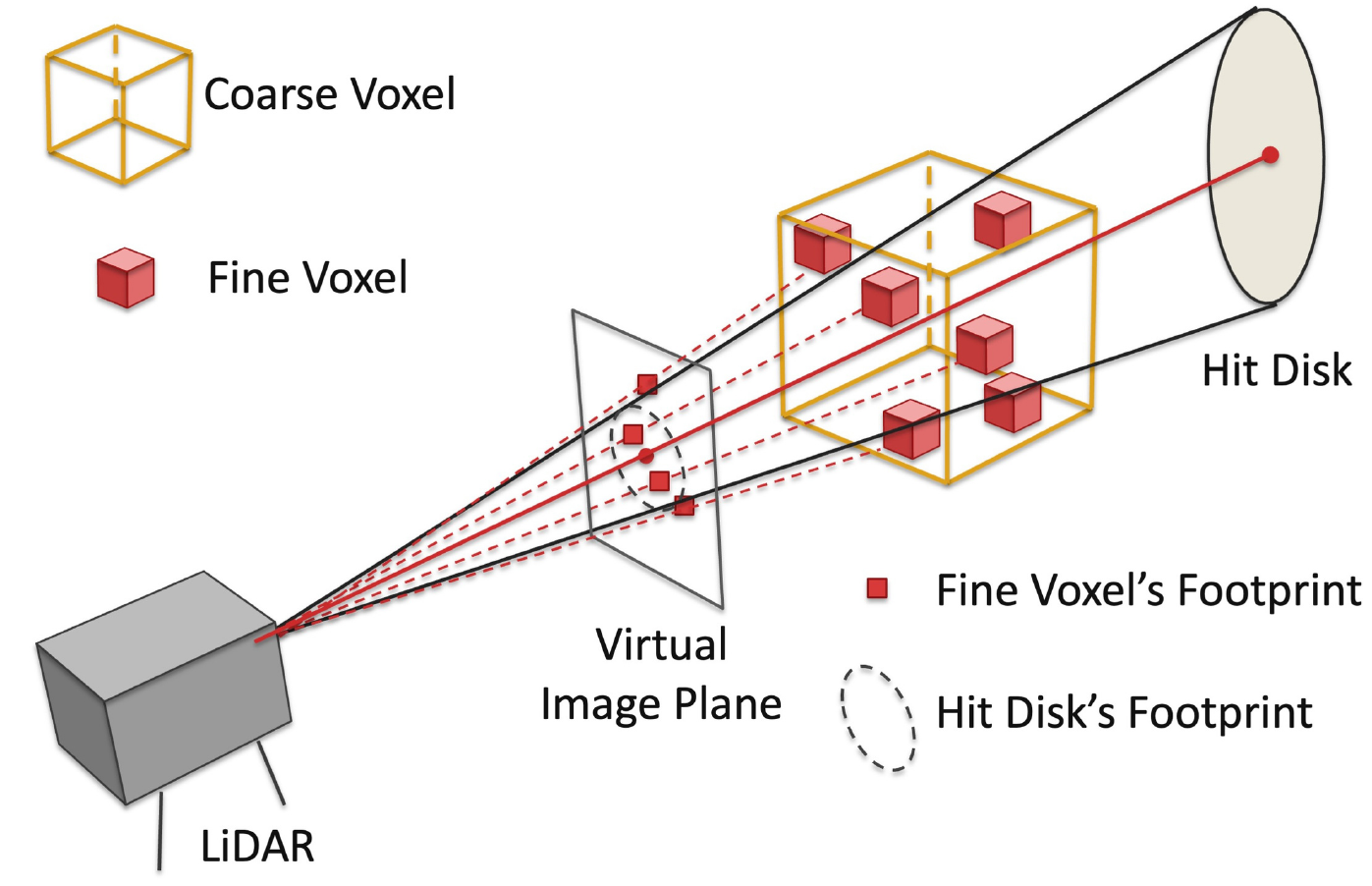}
    \caption{The proposed Splatting-Casting-Splatting Cone Casting.
    A LiDAR beam cone hits a surface in the ``Hit Disk'', which is first splatted to a virtual image plane as a footprint.
    Since the Hit Disk may be tilted, the depth of each footprint pixel can be different and is saved.
    Then a ray cast along the cone's center axis marks the coarse voxels it intersects,
    and all the fine voxels in coarse voxels are splatted to the image plane.
    A fine voxel whose footprint overlaps or lies in the Hit Disk's footprint, with a depth smaller than the pixel's, is free in the current scan.
    }
    \label{fig:cone_cast_schematic}
\end{figure}

To speed this up, we use the occlusion relationship between the LiDAR hits and voxels (Fig. \ref{fig:cone_cast_schematic}).
A cone hitting a plane leaves an elliptical footprint, the ``Hit Disk'', and the free voxels in the cone lie between the Hit Disk and the LiDAR origin.
Splatted onto a virtual image plane whose camera center is the LiDAR origin, a free voxel's footprint therefore lies within or overlaps a Hit Disk's footprint.
We call the set of all Hit Disk footprints on the virtual image plane (for one LiDAR scan) the Footprint Map.
Therefore, the computational complexity of one voxel's in-cone test is reduced from $O(m)$ (for $m$ cones) to $O(1)$, because we only need a single look-up into the Footprint Map at the voxel's projected footprint to test whether it lies within or overlaps the Hit Disks' footprint.
We sacrifice some accuracy by projecting only each voxel's center, which keeps the test real-time.
To further improve efficiency, we adopt a coarse-to-fine strategy that quickly rules out voxels in invalid regions, so that most of the splatted voxels lie inside cones.

\subsection{First Splatting for Footprint Map Generation}
We regard a Hit Disk as an ellipse in LiDAR space and splat it via the pinhole camera model to a virtual image plane to obtain its footprint.
If the virtual camera's center is not on the ellipse's plane, the projected footprint does not degenerate to a line; it is a nondegenerate conic.
Moreover, in the real world the Hit Disk is always in front of the LiDAR origin, so this conic is an ellipse rather than a hyperbola or parabola.
For a 360-degree LiDAR, we replace the single image plane with a cubemap, i.e., six square virtual image planes forming the faces of a cube.
Each face is a pinhole image plane, so every footprint remains an exact ellipse on the plane via camera projection; a panoramic (e.g., equirectangular) image would distort the footprints, increasingly toward its poles.

We obtain the projected ellipse's parameters by solving the camera projection equation, then traverse the pixels around its center and add to the Footprint Map those that satisfy the ellipse's equation.
Since Hit Disks are generally tilted with respect to the viewing ray, each pixel in a footprint has a different depth; we therefore also compute and store a depth value for each pixel in the Footprint Map.
Where footprints overlap, e.g., at a depth discontinuity, the pixel keeps the largest depth, which preserves the free space swept by the farther beam.
The voxels hit on the nearer surface are still recorded and are not marked free in that scan.

\subsection{Casting for Coarse Voxel Selection}
Even with the $O(1)$ lookup, splatting every voxel in the scan's AABB is costly, and only few of them lie inside the sparse cones:
for a 360-degree LiDAR with $50$\,m hits in every direction and a $10$\,m high AABB, the Occupancy Map's $0.1$\,m resolution gives $10^8$ voxels.
We therefore first perform Ray Casting via 3D-DDA on coarse voxels, marking the traversed ones.
Since a cone is wider than its axis, at each 3D-DDA step, we also mark neighboring coarse voxels according to the cone's cross-sectional radius at that depth.
Then we splat only the fine voxels within the marked coarse voxels, which significantly reduces the number of voxels to splat.

\subsection{Second Splatting for In-cone Test}
\looseness=-1
We splat each fine voxel's center onto the virtual image plane.
The voxel is free if its pixel falls within a footprint and its depth is smaller than the footprint depth stored at that pixel.
However, a cone thinner than a voxel holds almost no voxel center, especially when the voxel is near the LiDAR origin.
So this test finds little below the Coverage Distance.
There we mark free space by Ray Casting (3D-DDA) along the beam axis instead, and apply the center test beyond that distance.
On the beams of Table~\ref{tab:beam_divergence}, this test marks 23.8\%, 47.0\% and 36.6\% (AVIA, HDL-32E, OS2-128) of the voxels that the offline Cone Casting covers and Ray Casting misses.
The share is lowest for the AVIA, whose beam is thinner than a voxel along one axis over the whole range ($0.03^\circ$ gives a 5.2 cm width at 100 m).
\section{Proposed Cone-LIO}
\begin{figure}[htbp]
    \centering
    \includegraphics[width=1.0\linewidth]{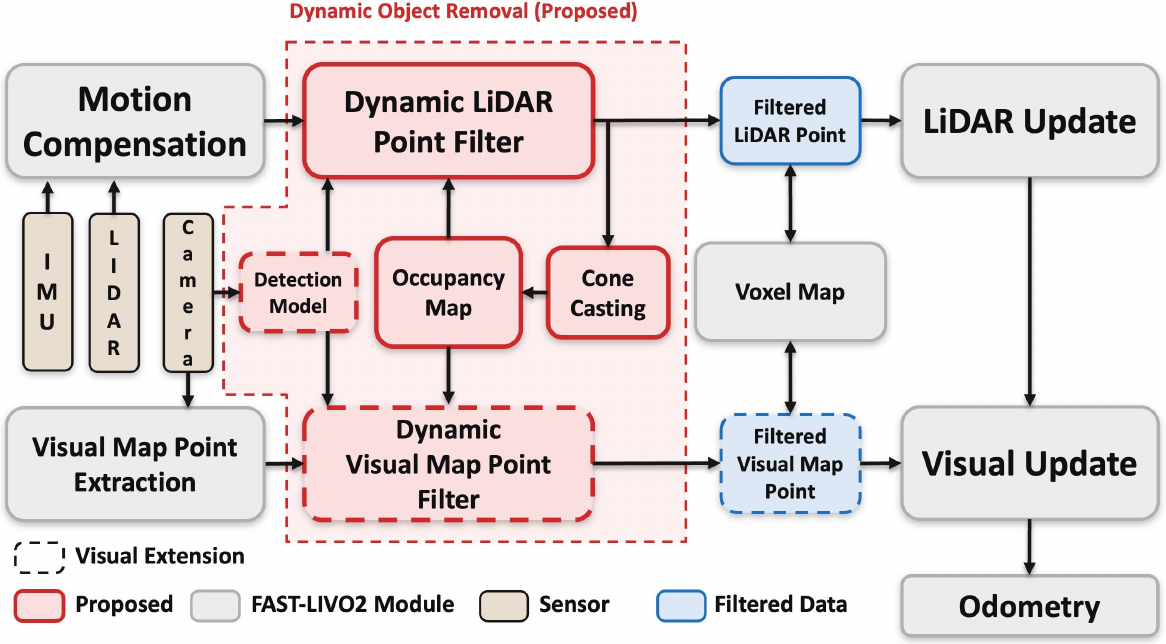}
    \caption{System overview of Cone-LIO.
    The proposed modules are highlighted in red.
    The camera branch is the visual extension of Sec.~\ref{sec:visual_removal}, active only in LIVO mode.}
    \label{fig:sys_overview}
\end{figure}
\subsection{System Overview}
As illustrated in Fig. \ref{fig:sys_overview}, Cone-LIO is built upon the LiDAR-Inertial pipeline of FAST-LIVO2.
We maintain its original architecture and reuse the Error-state Iterated Kalman Filter (ESIKF), the Voxel Map and the LiDAR Update.
To support our Cone Casting, we introduce an Occupancy Map into our system.
For every incoming LiDAR scan, the Dynamic LiDAR Point Filter looks up the Occupancy Map, removes the points in free voxels, and feeds the remaining points into the ESIKF for the LiDAR Update.
In the meantime, the Occupancy Map is updated from the complete LiDAR scan, before dynamic-point removal, via the Cone Casting method in Section IV.

\subsection{Map Structure}
\label{sec:map_structure}
The Occupancy Map, kept beside FAST-LIVO2's Voxel Map, follows the standard formulation (e.g., \cite{OctoMap, UFOMap, DUFOMap}): each voxel $\mathbf{n}$ holds a log-odds occupancy value $\texttt{L}(\mathbf{n})$.
This value is updated by incoming LiDAR scans: the free voxels identified by Cone Casting are incremented by $l_{\text{free}}$ (i.e., free logit), while hit voxels by $l_{\text{hit}}$ (i.e., hit logit).
The final logit of each voxel in the Occupancy Map is:
\begin{equation}
    \texttt{L}(\mathbf{n}) = n_{\text{hit}} \cdot l_{\text{hit}} + n_{\text{free}} \cdot l_{\text{free}}
\end{equation}
where $n_{\text{hit}}$ and $n_{\text{free}}$ are the number of times the voxel is marked as hit and free, respectively.
$n_{\text{free}}$ is not counted per cone: overlapping cones in one scan mark a voxel as free only once.
Then, a clamping strategy is applied to $\texttt{L}(\mathbf{n})$ to prevent over-confidence, and the occupancy state of each voxel is decided by the thresholds:
{\small
\begin{align}
    \texttt{L'}(\mathbf{n}) &= \text{min}(\text{max}(\texttt{L}(\mathbf{n}), \tau_{\text{min}}), \tau_{\text{max}}) \\
    \texttt{occ}(\mathbf{n}) &=
    \left\{\renewcommand{\arraystretch}{1.0}\begin{array}{@{}l@{\quad}l@{}}
    \text{free} & \text{if } \texttt{L'}(\mathbf{n}) \leq \tau_{\text{free}} \\
    \text{occupied} & \text{if } \texttt{L'}(\mathbf{n}) \geq \tau_{\text{occ}} \\
    \text{unknown} & \text{otherwise}
    \end{array}\right.
    \label{eqa:state}
\end{align}
}%
where $\tau_{\text{min}}$ and $\tau_{\text{max}}$ are the minimum and maximum bounds, and $\tau_{\text{free}}$ and $\tau_{\text{occ}}$ are the free and occupied thresholds.

We use the complete, unfiltered scan on purpose to update free and occupied evidence, since each beam's cone and hit are valid measurements whether or not the point is dynamic.
Under our occupancy settings (hit/miss probabilities of 0.8/0.25 and occupied/free thresholds of 0.8/0.2), a voxel with saturated free-space evidence (i.e., at the clamped free occupancy log-odds) requires nine consecutive hit observations to become occupied.
Since moving pedestrians typically occupy a given voxel only briefly, such sustained hits are unlikely, reducing the risk of falsely marking free space as occupied.

\begin{figure}[htbp]
    \includegraphics[width=0.485\linewidth]{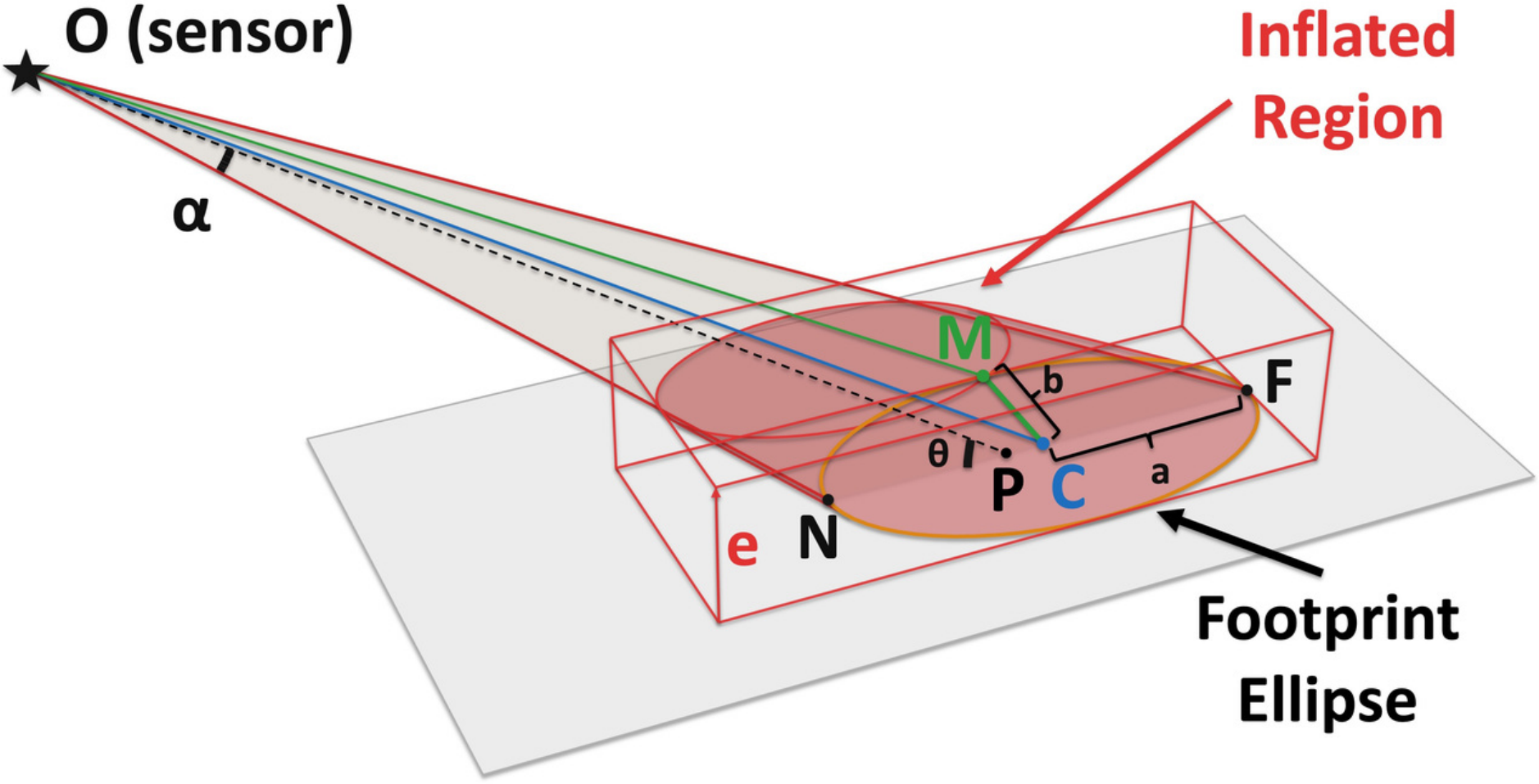}\hfill
    \includegraphics[width=0.485\linewidth]{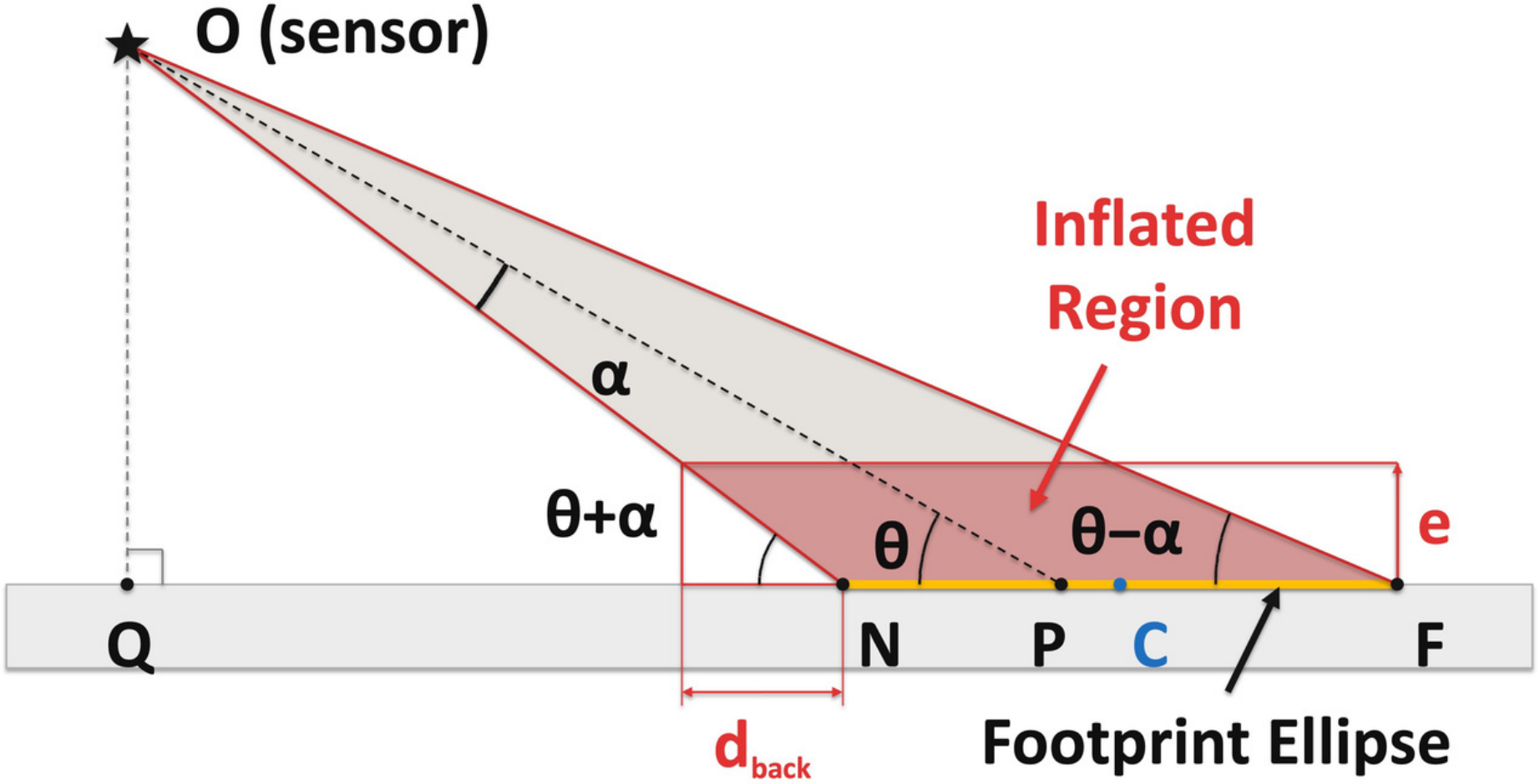}
    \renewcommand{\thefigure}{\arabic{figure}a}%
    \def\theHfigure{\arabic{figure}a}%
    \caption{The perspective view of a LiDAR cone hitting a plane. $P$ is the hit point, $C$ is the center of the Hit Disk. Ideally, we assume it is an ellipse. $N$ and $F$ are the major vertices of the ellipse. $M$ is one of the minor vertices. The inflated region is in red, which is determined by the cone's divergence angle $\alpha$, grazing angle $\theta$ and the distance $\|\mathbf{OP}\|$ between the hit and the LiDAR.}
    \label{fig:cone_inflate_half_width_derivation}
    \addtocounter{figure}{-1}%
    \renewcommand{\thefigure}{\arabic{figure}b}%
    \def\theHfigure{\arabic{figure}b}%
    \vspace{7pt}
    \caption{The side view of a LiDAR cone hitting a plane. The back-off distance $d_{back}$ is determined by the grazing angle $\theta$, the cone's divergence angle $\alpha$ and the extruding distance $e$.}
    \label{fig:cone_inflation_side_view}
\end{figure}
\subsection{Cone Inflation}
\label{sec:cone_inflation}
In Ray Casting methods, previous work (e.g., \cite{DUFOMap}) inflates the hit regions along the ray direction, providing a conservative strategy to prevent voxels from being overly marked as free due to measurement noise and pose errors.
This protection matters more in online odometry: if static voxels are incorrectly marked as free, subsequent LiDAR points falling within them may be removed as dynamic points, leaving fewer reliable constraints for the ESIKF and degrading subsequent pose estimates.
When these inaccurate poses are used for casting in later frames, more voxels may be incorrectly marked as free, further destabilizing the system.
We extend this strategy to Cone Casting and couple it with the map structure for more accurate inflation.
We inflate the cone's volume along the Hit Disk's normal, reusing the normals the Voxel Map already maintains; the inflated region is red in Fig.~\ref{fig:cone_inflate_half_width_derivation}.
For anisotropic LiDAR cones, we only use the larger divergence angle to provide a conservative inflation and simplify the calculation.

We calculate the AABB of this inflation volume, then traverse the voxels in this AABB to check if they intersect the volume.
If so, we mark them as hit and update their logit.
The AABB is extruded from the hit surface in its normal direction by a distance $e$, encompassing the elliptical Hit Disk.
It also covers the back-off area, as shown in Fig. \ref{fig:cone_inflation_side_view}.
So its size is
\begin{equation}
    (2a + d_{back}) \times 2b \times e,
\end{equation}
where $a$ and $b$ are the semi-major and semi-minor axes of the Hit Disk.

We take the LiDAR position as the origin $O$, with $\theta$ the grazing angle between the beam axis $\mathbf{OP}$ and the surface, $\alpha$ the beam's half divergence angle, and $Q$ the foot of the perpendicular from $O$ to the surface.
The major axis $NF$ lies in the plane of Hit Disk, the cone's near and far edges meet the surface at angles $\theta + \alpha$ and $\theta - \alpha$, respectively:
{\small
\begin{align}
    a &= \frac{\|\mathbf{QF}\| - \|\mathbf{QN}\|}{2} = (\frac{\|\mathbf{OQ}\|}{\tan{(\theta - \alpha)}} - \frac{\|\mathbf{OQ}\|}{\tan{(\theta + \alpha)}}) \cdot \frac{1}{2}
\end{align}
}
For $b = \|\mathbf{CM}\|$, note that the hit point $P$ is not the center of the ellipse unless $\theta = 90^\circ$; the center is the midpoint $C$ of $NF$.
Let $\mathbf{u}$ be the unit vector from $O$ to $P$.
The minor vertex $M$ lies on the cone, so $\mathbf{OM} \cdot \mathbf{u} = \|\mathbf{OM}\| \cos\alpha$; and $\mathbf{CM}$ is perpendicular to both $\mathbf{u}$ and $\mathbf{OC}$, so $\mathbf{OM} \cdot \mathbf{u} = \mathbf{OC} \cdot \mathbf{u}$ and $\|\mathbf{OM}\|^2 = \|\mathbf{OC}\|^2 + b^2$.
Combining these with $\mathbf{OC} = (\mathbf{ON} + \mathbf{OF})/2$ gives
\begin{equation}
    b = \sqrt{\|\mathbf{ON}\| \cdot \|\mathbf{OF}\|} \cdot \sin\alpha.
\end{equation}
At the height $e$, the near edge $ON$ lies a distance $d_{back}$ before $N$:
\begin{equation}
    d_{back} = \frac{e}{\tan(\theta + \alpha)}.
\end{equation}
Near grazing incidence, $a$ grows without bound as $\theta \to \alpha$ and $d_{back}$ becomes large as well.
We therefore inflate the hit by a sphere of radius $\|\mathbf{OP}\|\tan\alpha + e$ instead when $\sin\theta < 0.02$ or the Voxel Map has no normal at the hit.

\subsection{Extension to Visual Fusion}
\label{sec:visual_removal}
FAST-LIVO2 also fuses camera information through its Visual Update (LIVO mode).
We carry the removal cues over to the visual pipeline to mitigate dynamic interference.
We detect humans, a common class of potentially dynamic objects, with an off-the-shelf detector (e.g., YOLO \cite{yolo11_ultralytics}) and track and stabilize their bounding boxes across frames with a Kalman Filter-based tracker (e.g., SORT \cite{SORT}).
We do not remove vehicles by class, because parked vehicles are common, static and provide valid constraints; moving vehicles are left to Cone Casting, which is class-agnostic.
The LiDAR points projected into each box are clustered by spatial proximity, seeded from the point nearest the box center, which separates the object's points from the background in the box; the cluster is removed before pose estimation.

For Visual Map Point (VMP) filtering: (1) an existing VMP is neither extracted nor updated from the Voxel Map when its image patch overlaps any bounding box; (2) no new VMP is created when it lies in a free voxel of the Occupancy Map.

\section{EXPERIMENTS}
Our method is evaluated on three datasets with different LiDAR types and platforms, summarized in Table~\ref{tab:dataset_summary}.
\begin{table}[h]
    \centering
    \caption{Comparison of LiDAR types, hardware settings and environments in tested datasets.}
    \label{tab:dataset_summary}
    \resizebox{\columnwidth}{!}{%
    \begin{threeparttable}
    \renewcommand{\arraystretch}{1.0}
    \begin{tabular}{cccccc}
        \toprule
        \textbf{Dataset} & \makecell{\textbf{LiDAR} \\ \textbf{Hardware Setting}} & \makecell{\textbf{Environment} \\ \textbf{Description}} & \textbf{Sequence} & \textbf{Duration(s)} & \makecell{\textbf{Time} \\ \textbf{Interval(s)}} \\
        \midrule

        \multirow{5}{*}{UrbanNav}
        & \multirow{5}{*}{\makecell{Velodyne HDL-32E \\ Mounted on Car}}
        & \multirow{5}{*}{\makecell{Urban Canyon \\ Busy Traffic \\ Dense Pedestrians}}
        & Medium & 255 & 145 - 400 \\
        & & & Harsh\_1 & 390 & 570 - 960 \\
        & & & Harsh\_2 & 1293 & 1020 - 2313 \\
        & & & Deep\_1 & 473 & 408 - 881 \\
        & & & Deep\_2 & 470 & 920 - 1390\\
        \midrule

        \multirow{3}{*}{HeLiPR}
        & \multirow{3}{*}{\makecell{Livox AVIA \\  Ouster2-128 \\ Mounted on Car}}
        & \multirow{3}{*}{\makecell{Highway \\ Busy Traffic \\ Sparse Pedestrians}}
        & RiverSide05 & 765 & 90 - 855 \\
        & & & KAIST05 & 1012 & 235 - 1247 \\
        & & & Bridge02 & 2497 & 64 - 2561 \\
        \midrule

        \multirow{4}{*}{HK-MEMS}
        & \multirow{4}{*}{\makecell{Ouster1-32 \\ Handheld}}
        & \multirow{4}{*}{\makecell{Sidewalk \\ Busy Traffic \\ Extreme Pedestrians}}
        & MongKok\_1 & 384 & 0 - 384 \\
        & & & MongKok\_2 & 554 & 0 - 554 \\
        & & & HungHom\_1 & 346 & 0 - 346 \\
        & & & HungHom\_2 & 151 & 0 - 151 \\
        \bottomrule
    \end{tabular}
    \end{threeparttable}%
    }
\end{table}

\subsection{Dataset Description}
UrbanNav \cite{UrbanNav} is a car-borne dataset for localization in urban canyons.
We use its three most dynamically challenging sequences (``Medium'', ``Harsh'', ``Deep''), which traverse busy traffic (e.g., side-by-side driving or oncoming vehicles) and crowded pedestrians.
Since the dynamic disturbances are unevenly distributed, we select the most challenging segments within the sequences.
Table~\ref{tab:ate_dataset} also reports the three complete sequences.

HeLiPR \cite{HeLiPR} is also car-borne, with an Ouster OS2-128 and a Livox AVIA LiDAR, in long-distance, busy driving with fewer pedestrians but more aggressive vehicles than UrbanNav.
We evaluate its most dynamically challenging sequences (``Bridge02'', ``KAIST05'', ``RiverSide05''), each from the initial stationary period for IMU initialization.
``Bridge02'' and ``RiverSide05'' repeat laps around the same route, but we only use the first lap, because for all tested methods the first-lap drift already causes map layering (vertical map offset on revisit), corrupting subsequent pose estimation.

HK-MEMS \cite{HK_MEMS_Dataset} is a handheld platform whose camera extrinsics are inaccurate, as its authors confirmed to us, so images are only for visualization.
It also provides a RoboSense M1 LiDAR, which among the baselines only FAST-LIO2 supports, so we use its Ouster OS1-32.
We exclude its driving sequences (covered by UrbanNav and HeLiPR) and ``HungHom\_3'', whose only ground truths are routes on satellite maps, too coarse for evaluation; the remaining walking sequences have GPS ground truth or, as each returns to its start, a start-to-end error.
In ``MongKok\_1'' and ``MongKok\_2'' the collector pushes through crowds in shopping areas where moving forward is sometimes impossible, whereas ``HungHom\_1'' and ``HungHom\_2'' are mild, with sparse pedestrians.
Sequence ``MongKok\_3'' is omitted because all methods, including ours, fail at the same location: the entrance tunnel from the ground to the subway, where tunnel degeneracy combines with pedestrian occlusion.
For the camera ablation (Table~\ref{tab:camera_ablation}) we add M3DGR~\cite{M3DGR} Dynamic03 and Dynamic04.

\subsection{Benchmark Experiments}
\label{sec:benchmark}
\begin{table}[!t]
    \vspace{5.2pt}
    \caption{Translational errors (meters) of the compared methods}
    \label{tab:ate_dataset}
    \vspace{-3.5pt}
    \centering
    \scriptsize
    \setlength{\aboverulesep}{0.2ex}\setlength{\belowrulesep}{0.3ex}
    \setlength{\tabcolsep}{1.2pt}
    \renewcommand\arraystretch{1.0}
    \resizebox{\columnwidth}{!}{%
    \begin{threeparttable}
    \begin{tabular}{clccccccccccc}
        \toprule
        & \multirow{2}{*}[-1pt]{\makecell{Seq.}} & \multirow{2}{*}[-1pt]{\makecell{LIO-\\SAM}} & \multirow{2}{*}[-1pt]{\makecell{FAST-\\LIO2}} & \multicolumn{2}{c}{FAST-LIVO2} & \multirow{2}{*}[-1pt]{\makecell{Dynamic-\\LIO}} & \multirow{2}{*}[-1pt]{\makecell{BTSA}} & \multirow{2}{*}[-1pt]{\makecell{Fang\\et al.}} & \multirow{2}{*}[-1pt]{\makecell{STATIC-\\LIO}} & \multirow{2}{*}[-1pt]{\makecell{CC-\\MLS}} & \multicolumn{2}{c}{Ours} \\
        \cmidrule(lr){5-6}\cmidrule(lr){12-13}
        & & & & LIO & LIVO & & & & & & LIO & LIVO \\
        \midrule
        \multirow{9}*{\rotatebox{90}{UrbanNav}}
        & Med & 2.668 & 2.272 & 2.203 & 2.205 & 2.907 & 3.543 & 1.880 & 1.964 & \underline{1.867} & 1.980 & \textbf{1.748} \\
        & H$_1$ & 2.267 & 3.183 & 1.981 & 1.906 & 2.928 & 2.425 & 2.030 & \textbf{1.521} & 2.036 & 1.859 & \underline{1.616} \\
        & H$_2$ & $\times$ & 2.878 & 2.735 & 2.207 & \underline{1.854} & 3.407 & 2.114 & 2.752 & \textbf{1.828} & 2.093 & 2.067 \\
        & D$_1$ & \underline{2.728} & 3.064 & 4.209 & 4.302 & 4.464 & 4.914 & 3.239 & \textbf{1.013} & 3.230 & 3.452 & 3.261 \\
        & D$_2$ & 2.009 & 1.995 & \underline{1.757} & 1.793 & 3.153 & 2.147 & 2.289 & 3.305 & 2.807 & \textbf{1.408} & 1.797 \\
        \cmidrule(l){2-13}
        & \multicolumn{12}{l}{\textit{Complete sequences:}} \\
        & Med & 7.163 & 10.168 & 6.414 & 5.871 & $\times$ & 6.156 & 7.042 & \underline{5.268} & 7.137 & \textbf{4.475} & 10.825 \\
        & H & 3.491 & 7.910 & 3.279 & 3.415 & 4.042 & 2.984 & \underline{2.791} & 5.242 & 4.498 & \textbf{2.424} & 5.165 \\
        & D & 10.236 & 7.441 & 6.303 & 20.331 & 7.302 & \textbf{6.028} & 7.103 & 10.315 & 7.622 & \underline{6.059} & 7.939 \\
        \midrule
        \multirow{6}*{\rotatebox{90}{HeLiPR}}
        & R$_5$(A) & - & 64.243 & 36.781 & - & $\times$ & $\times$ & \underline{13.256} & \textbf{10.369} & 17.508 & 18.810 & - \\
        & R$_5$(O) & $\times$ & 4.932 & 4.606 & - & $\times$ & 7.821 & 5.440 & \underline{4.527} & 5.180 & \textbf{4.259} & - \\
        & K$_5$(A) & - & 3.821 & 3.616 & - & $\times$ & 13.732 & 4.050 & 3.494 & \underline{3.112} & \textbf{2.909} & - \\
        & K$_5$(O) & $\times$ & 1.946 & 1.554 & - & $\times$ & 2.070 & 1.540 & 1.644 & \textbf{1.460} & \underline{1.533} & - \\
        & B$_2$(A) & - & 65.124 & 31.303 & - & $\times$ & 43.263 & 68.239 & \textbf{13.203} & 33.159 & \underline{29.121} & - \\
        & B$_2$(O) & $\times$ & \textbf{10.701} & 13.801 & - & $\times$ & 21.576 & 11.350 & \underline{10.775} & 11.106 & 12.233 & - \\
        \midrule
        \multirow{5}*{\rotatebox{90}{HK-MEMS}}
        & HH$_1$ & 4.009 & 0.298 & 0.289 & - & 0.294 & 0.354 & \textbf{0.256} & \underline{0.258} & 0.276 & 0.291 & - \\
        & HH$_2$ & $\times$ & 3.202 & 3.148 & - & 3.219 & 3.212 & \underline{3.146} & \textbf{3.145} & \textbf{3.145} & \textbf{3.145} & - \\
        \cmidrule(l){2-13}
        & \multicolumn{12}{l}{\textit{Start-to-end error (m):}} \\
        & MK$_1$ & 10.862 & 3.229 & 0.273 & - & $\times$ & \underline{0.118} & 2.348 & 0.855 & 1.783 & \textbf{0.046} & - \\
        & MK$_2$ & $\times$ & 6.121 & 3.381 & - & $\times$ & 5.985 & 3.175 & \underline{2.407} & \textbf{0.710} & 2.812 & - \\
        \bottomrule
    \end{tabular}
    \begin{tablenotes}\urlstyle{same}
        \item[1] ``$\times$'': total failure; ``-'': not compatible. \textbf{Bold}, \underline{underline}: best, second-best per row; ties share the mark.
        \item[2] Med: Medium; H$_i$, D$_i$, HH$_i$, MK$_i$: Harsh\_$i$, Deep\_$i$, HungHom\_$i$, MongKok\_$i$; R$_5$, K$_5$, B$_2$: RiverSide05, KAIST05, Bridge02; (A), (O): AVIA, Ouster. MK$_1$ and MK$_2$ use start-to-end error; others report the ATE RMSE via evo~\cite{evo_tool}. ``Complete sequences'': the whole Medium, Harsh and Deep sequences.
        \item[3] CC-MLS runs in its two-pass mode, with its backend disabled.
    \end{tablenotes}
    \end{threeparttable}%
    }
\end{table}

Since our core contribution, the Cone Casting, operates in the LiDAR domain, we benchmark primarily against state-of-the-art LIO methods (including LIO mode of baseline FAST-LIVO2).
The visual extension is evaluated only on UrbanNav and M3DGR; HeLiPR has no camera, and HK-MEMS's camera extrinsics are inaccurate.
The benchmarking methods are: LIO-SAM \cite{LIO-SAM}; FAST-LIO2 \cite{FAST-LIO2}; FAST-LIVO2;
Dynamic-LIO \cite{dynamic-lio}, BTSA \cite{BTSA}, Fang et al. \cite{Fang2024}, STATIC-LIO \cite{STATIC-LIO}, and CC-MLS \cite{CC-MLS}.
For LIO-SAM, its loop-closure module is removed.
Parameters that can be shared across the methods (e.g., IMU covariance, bias) are kept consistent and remain unchanged across all sequences within each dataset.

The settings of our own modules are:
virtual image resolution: $4096 \times 4096$ pixels per cubemap face;
Occupancy Map voxel $r = 0.1$\,m and coarse block $0.8$\,m;
lidar cone angle $\alpha$ is extracted from each datasheet and rounded up: $0.2^\circ \times 0.08^\circ$ (HDL-32E), $0.1^\circ \times 0.1^\circ$ (OS2-128), $0.03^\circ \times 0.28^\circ$ (AVIA) and $0.2^\circ \times 0.2^\circ$ (OS1-32);
hit/miss probabilities $0.7/0.3$ (HDL-32E), $0.8/0.3$ (OS2-128, AVIA) and $0.8/0.25$ (OS1-32), whose log-odds are $l_{\text{hit}}$ and $l_{\text{free}}$;
$\tau_{\text{occ}}$ and $\tau_{\text{free}}$ at probabilities $0.8$ and $0.2$;
$\tau_{\text{max}}/\tau_{\text{min}} = +3.5/-10.6$;
$e = 0.1$\,m;
the detector YOLO11x~\cite{yolo11_ultralytics} on the person class only, confidence $0.4$, NMS IoU $0.45$.
Table~\ref{tab:ate_dataset} reports the root mean squared error (RMSE) of the absolute trajectory error (ATE).
\subsection{Experiment Results}
Our method is the best or second best on 12 of 18 sequences.
In the most extreme case ``MongKok\_1'', our method returns to the starting point with a start-to-end error of $0.046$\,m, while the second best reaches $0.118$\,m, more than twice ours.

Against FAST-LIVO2 in the same LIO mode, our method is more accurate on 17 of the 18 sequences (the exception ``HungHom\_1'': $0.291$ against $0.289$\,m), which suggests that the gain comes from the dynamic point removal.
The only exceptions are ``HungHom\_1'' and ``HungHom\_2'': the difference in RMSE across all methods is small, because the dynamic disturbances there are sparse and the collector mostly walks in a straight line.
There, the static-world assumption still largely holds, so the baseline methods perform well and any kind of dynamic removal brings limited benefit.

\subsection{Ablation Study}
\begin{table}[!t]
    \caption{Ablation of the dynamic point removal module in LIO mode (notation as in Table~\ref{tab:ate_dataset})}
    \label{tab:ablation}
    \centering
    \scriptsize
    \setlength{\aboverulesep}{0.2ex}\setlength{\belowrulesep}{0.3ex}
    \setlength{\tabcolsep}{3pt}
    \renewcommand\arraystretch{1.0}
    \begin{tabular}{clcccc}
        \toprule
        & Seq. & MapMOS & Ray Casting & w/o Cone Infl. & Cone Casting (Ours) \\
        \midrule
        \multirow{5}*{\rotatebox{90}{UrbanNav}}
        & Med & 2.296 & 2.047 & \textbf{1.824} & \underline{1.980} \\
        & H$_1$ & 1.910 & \underline{1.883} & 2.017 & \textbf{1.859} \\
        & H$_2$ & 2.198 & \underline{1.868} & \textbf{1.834} & 2.093 \\
        & D$_1$ & 4.218 & 3.572 & \textbf{3.031} & \underline{3.452} \\
        & D$_2$ & 1.708 & \underline{1.402} & \textbf{1.057} & 1.408 \\
        \midrule
        \multirow{6}*{\rotatebox{90}{HeLiPR}}
        & R$_5$(A) & \underline{20.228} & $\times$ & $\times$ & \textbf{18.810} \\
        & R$_5$(O) & \underline{4.956} & 10.432 & 12.832 & \textbf{4.259} \\
        & K$_5$(A) & \underline{3.497} & 3.526 & 14.696 & \textbf{2.909} \\
        & K$_5$(O) & \underline{2.025} & 4.741 & 7.700 & \textbf{1.533} \\
        & B$_2$(A) & 38.147 & \textbf{28.774} & $\times$ & \underline{29.121} \\
        & B$_2$(O) & 14.947 & 12.323 & \textbf{10.575} & \underline{12.233} \\
        \midrule
        \multirow{5}*{\rotatebox{90}{HK-MEMS}}
        & HH$_1$ & \textbf{0.289} & 0.298 & 0.352 & \underline{0.291} \\
        & HH$_2$ & \textbf{3.145} & \underline{3.148} & 3.152 & \textbf{3.145} \\
        \cmidrule(l){2-6}
        & \multicolumn{5}{l}{\textit{Start-to-end error (m):}} \\
        & MK$_1$ & \underline{0.239} & 0.364 & 0.394 & \textbf{0.046} \\
        & MK$_2$ & 3.534 & 3.486 & \textbf{1.689} & \underline{2.812} \\
        \bottomrule
    \end{tabular}
\end{table}

\begin{table}[!t]
    \caption{Ablation of the camera and the detector (ATE RMSE, m)}
    \label{tab:camera_ablation}
    \centering
    \scriptsize
    \setlength{\aboverulesep}{0.2ex}\setlength{\belowrulesep}{0.3ex}
    \setlength{\tabcolsep}{2.2pt}
    \renewcommand\arraystretch{1.2}
    \begin{threeparttable}
    \begin{tabular*}{\columnwidth}{@{\extracolsep{\fill}}ccc*{7}{c}}
        \toprule
        \multirow{2}{*}[-1pt]{Mode} & \multirow{2}{*}[-1pt]{\makecell{Cone\\Casting}} & \multirow{2}{*}[-1pt]{Detector} & \multicolumn{5}{c}{UrbanNav} & \multicolumn{2}{c}{M3DGR~\cite{M3DGR}} \\
        \cmidrule(lr){4-8}\cmidrule(lr){9-10}
        & & & Med & H$_1$ & H$_2$ & D$_1$ & D$_2$ & Dyn03 & Dyn04 \\
        \midrule
        \multirow{2}{*}{LIO} &  &  & 2.288 & \textbf{1.883} & \underline{2.484} & 3.881 & 1.657 & 0.253 & 0.437 \\
         & $\checkmark$ &  & \underline{2.091} & 1.912 & \textbf{2.419} & \underline{3.643} & \textbf{1.328} & 0.240 & \textbf{0.210} \\
        \midrule
        \multirow{4}{*}{LIVO} &  &  & 2.362 & \underline{1.897} & 7.026 & 5.577 & 2.371 & 0.263 & 0.589 \\
         &  & $\checkmark$ & 2.350 & 103.192 & 2.485 & 5.611 & 1.569 & \underline{0.234} & \underline{0.357} \\
         & $\checkmark$ &  & 2.128 & 2.071 & 3.298 & 3.663 & \underline{1.341} & 0.235 & 0.390 \\
         & $\checkmark$ & $\checkmark$ & \textbf{1.914} & 2.410 & 3.671 & \textbf{3.474} & 1.397 & \textbf{0.231} & 0.394 \\
        \bottomrule
    \end{tabular*}
    \begin{tablenotes}
        \item[1] Our system with its modules switched. Cone Casting: the occupancy map and its LiDAR and map-point filters; detector: YOLO and SORT masks, which also remove the LiDAR clusters they seed.
        \textbf{Bold}, \underline{underline}: best, second-best.
    \end{tablenotes}
    \end{threeparttable}
\end{table}

\begin{figure}[!b]
    \centering
    \includegraphics[width=0.75\linewidth]{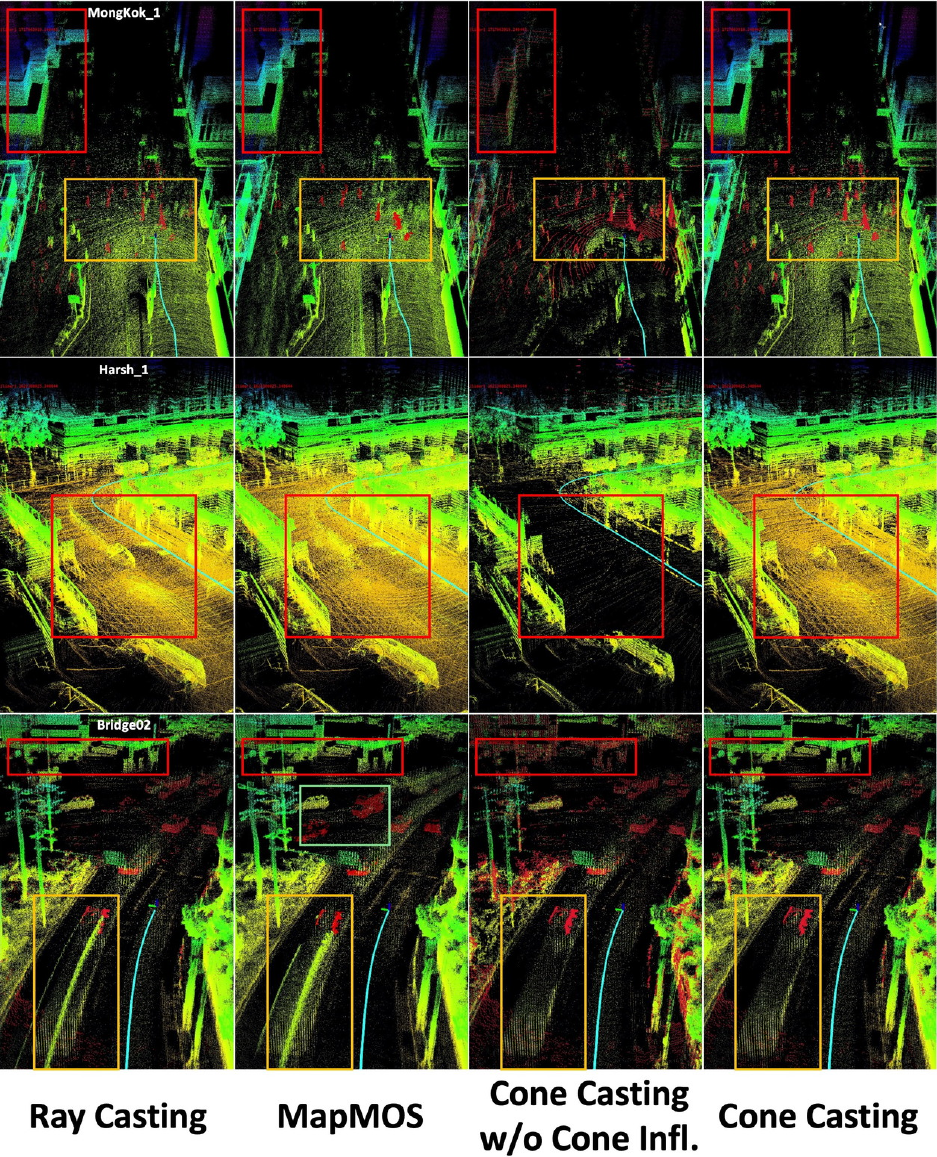}
    \caption{Qualitative comparison of dynamic point removal. Removed points are in red.
    In ``MongKok\_1'', ``Cone Casting'' removes more pedestrian points than ``Ray Casting'' and ``MapMOS'' (yellow box) and,
      unlike ``w/o Cone Infl.'', keeps the static ground and walls (red \& yellow box).
    In ``Harsh\_1'' and ``Bridge02'': ``Ray Casting'' and ``MapMOS'' fail to remove enough points on the vehicles, leaving ghost trails.
    ``MapMOS'' also produces false removals in ``Bridge02'' (green box), and ``w/o Cone Infl.'' removes nearly all ground and wall points (red boxes);
    ``Cone Casting'' keeps the static points while removing the dynamic ones.
    }
    \label{fig:qualitative_dynamic_point_removal_compare}
\end{figure}
We evaluate four configurations, all four share an identical LIO pipeline and the only difference is in the dynamic point removal module: ``Ray Casting'': Ray Casting-based dynamic point removal; ``w/o Cone Infl.'': Cone Casting-based dynamic point removal but without Cone Inflation; ``Cone Casting'': Cone Casting-based dynamic point removal and Cone Inflation; ``MapMOS'': MapMOS as the removal module.
MapMOS represents the learning-based methods because it is LiDAR-type agnostic, unlike \cite{MF-MOS,CV-MOS,StreamMOS}, and registers scans with its internal KISS-ICP \cite{KISS-ICP}, whereas \cite{MF-MOS,CV-MOS,StreamMOS,MambaMOS} need ground-truth poses, which would leak ground truth into the odometry evaluation.
It runs far from real time (\(\sim\)2\,Hz) and serves only as a reference for dynamic point removal.

Fig.~\ref{fig:qualitative_dynamic_point_removal_compare} compares the removal qualitatively.
According to the quantitative results in Table \ref{tab:ablation}, the Ray Casting method produces comparable results in some moderately dynamic sequences (e.g., ``Harsh\_2'' and ``Deep\_2''), but in highly dynamic sequences (e.g., ``MongKok\_1'', ``MongKok\_2'', and the HeLiPR sequences), its performance degrades because it fails to remove enough dynamic points.
On ``MongKok\_1'' both partial variants are even worse than FAST-LIVO2 while the full method reaches the lowest error: Ray Casting leaves pedestrian points in the scan, and ``w/o Cone Infl.'' decimates pedestrian, ground and wall points (Fig.~\ref{fig:qualitative_dynamic_point_removal_compare}); in a crowd that already hides much of the static scene, such incomplete or indiscriminate removal can cost more than it gains.

The ``w/o Cone Infl.'' achieves the lowest error in some sequences (e.g., ``Deep\_2'', ``MongKok\_2''), but severely degrades in others (e.g., some sequences in HeLiPR).
This suggests that aggressive filtering helps when the geometry is rich, but hurts when the geometry is sparse.
Sequences that benefit are medium-to-low-speed moving scenarios in urban canyons, where buildings provide abundant geometric features, so enough noiseless points may survive the aggressive filtering.
On HeLiPR, by contrast, fast highway driving in open, geometrically sparse surroundings leaves the system reliant on few constraints, so the aggressive deletion makes it fail or degrade on five of the six sequences.
Therefore, Cone Inflation trades some peak accuracy for robustness, keeping the system stable on every sequence in Table~\ref{tab:ablation}.

In terms of the visual extension, according to Table~\ref{tab:ate_dataset} and Table~\ref{tab:camera_ablation}, bringing the visual part does not introduce consistent improvement.
On the complete UrbanNav sequences, LIVO mode is less accurate than LIO mode.
It is also less repeatable: over ten runs of rows 2 and 6 of Table~\ref{tab:camera_ablation}, the standard deviation is at most 0.13\,m in LIO mode and 4.74\,m in LIVO mode.
We therefore claim no accuracy gain from the visual extension; the claims of this paper stay in the LIO's scope, where Cone Casting and Cone Inflation take effect.
\subsection{Point-level Evaluation}
\begin{figure}[!t]
    \centering
    \includegraphics[width=1.0\linewidth, trim=0 4.0bp 0 1.6bp, clip]{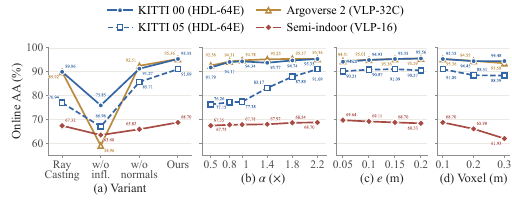}
    \caption{Point-level ablation (a) and sensitivity (b)--(d) on the DynamicMap benchmark~\cite{DynamicMap}.
    $\alpha$: the multiple of the lidar beam divergence angle (e.g., $1.0$: the angle from datasheet); $e$: the inflation distance along the ray; voxel: the Occupancy Map voxel size.}
    \label{fig:point_level_sensitivity}
\end{figure}

Table~\ref{tab:point_level} measures the removal apart from odometry on the DynamicMap benchmark~\cite{DynamicMap}, with ground-truth poses for every method, against Removert~\cite{Removert}, ERASOR~\cite{ERASOR}, OctoMap, DUFOMap, Dynablox, MapMOS and the removal modules of Fang et al.~\cite{Fang2024}, STATIC-LIO~\cite{STATIC-LIO}, and CC-MLS~\cite{CC-MLS}.
We follow the metrics in \cite{DynamicMap}, using Static Accuracy (SA), Dynamic Accuracy (DA) and Associated Accuracy (AA) to measure the removal quality.
In both online and offline methods, Ours has the best or second best AA on every sequence, not counting MapMOS on KITTI 00 and 05, which are in its training set.
Fig.~\ref{fig:point_level_sensitivity}(a) separates our components: without Cone Inflation, Cone Casting removes the most dynamic points but also more static ones, making the AA lower; with it, AA is the highest of the three arms on every sequence; (b)--(d) vary the beam angle, $e$ and the voxel size one at a time.
\begin{table}[!t]
    \caption{Dynamic point removal on the DynamicMap benchmark~\cite{DynamicMap} (\%)}
    \label{tab:point_level}
    \centering
    \scriptsize
    \setlength{\aboverulesep}{0.2ex}\setlength{\belowrulesep}{0.3ex}
    \setlength{\tabcolsep}{1.2pt}
    \renewcommand\arraystretch{1.2}
    \resizebox{\columnwidth}{!}{%
    \begin{threeparttable}
    \begin{tabular}{cl*{12}{c}}
        \toprule
        & \multirow{2}{*}[-1pt]{Method} & \multicolumn{3}{c}{KITTI 00} & \multicolumn{3}{c}{KITTI 05} & \multicolumn{3}{c}{Argoverse 2} & \multicolumn{3}{c}{Semi-indoor} \\
        \cmidrule(lr){3-5}\cmidrule(lr){6-8}\cmidrule(lr){9-11}\cmidrule(lr){12-14}
        & & SA$\uparrow$ & DA$\uparrow$ & AA$\uparrow$ & SA$\uparrow$ & DA$\uparrow$ & AA$\uparrow$ & SA$\uparrow$ & DA$\uparrow$ & AA$\uparrow$ & SA$\uparrow$ & DA$\uparrow$ & AA$\uparrow$ \\
        \midrule
        \multirow{6}*{\rotatebox{90}{Offline}}
        & Removert & 99.44 & 41.53 & 64.26 & 99.42 & 22.28 & 47.06 & 98.97 & 31.16 & 55.53 & 99.87 & 17.28 & 41.54 \\
        & ERASOR & 66.71 & 98.54 & 81.07 & 69.40 & 99.06 & 82.92 & 77.49 & 99.18 & 87.67 & 80.03 & 79.64 & 79.83 \\
        & OctoMap & 68.05 & 99.69 & 82.37 & 66.28 & 99.24 & 81.10 & 69.04 & 97.50 & 82.04 & 78.99 & 89.96 & 84.30 \\
        & DUFOMap & 97.96 & 98.72 & \textbf{98.34} & 97.30 & 96.80 & \underline{97.05} & 96.67 & 88.90 & \textbf{92.70} & 99.64 & 83.00 & \textbf{90.94} \\
        & Fang et al. & 99.94 & 77.40 & 87.95 & 99.95 & 32.93 & 57.37 & 99.98 & 27.29 & 52.24 & 99.99 & 3.20 & 17.88 \\
        & Ours & 96.92 & 97.79 & \underline{97.36} & 97.71 & 98.67 & \textbf{98.19} & 84.21 & 97.35 & \underline{90.54} & 91.44 & 86.15 & \underline{88.76} \\
        \midrule
        \multirow{6}*{\rotatebox{90}{Online}}
        & DUFOMap & 98.38 & 91.42 & \underline{94.84} & 97.74 & 70.55 & 83.04 & 98.88 & 72.34 & 84.58 & 99.98 & 31.58 & 56.19 \\
        & Dynablox & 96.76 & 90.68 & 93.67 & 97.80 & 88.68 & \textbf{93.13} & 97.85 & 90.52 & \underline{94.11} & 97.64 & 40.10 & \underline{62.57} \\
        & CC-MLS & 99.56 & 15.27 & 38.99 & 99.53 & 11.49 & 33.82 & 99.81 & 13.82 & 37.15 & 99.94 & 1.78 & 13.33 \\
        & STATIC-LIO & 84.26 & 76.22 & 80.14 & 78.42 & 59.04 & 68.05 & 87.75 & 76.94 & 82.17 & 98.20 & 32.61 & 56.59 \\
        & MapMOS$^\dagger$ & 99.99 & 91.05 & 95.42 & 99.91 & 93.78 & 96.79 & 99.96 & 86.46 & 92.96 & 99.99 & 17.82 & 42.22 \\
        & Ours & 96.24 & 94.48 & \textbf{95.35} & 94.92 & 87.41 & \underline{91.09} & 95.72 & 95.00 & \textbf{95.36} & 95.91 & 49.21 & \textbf{68.70} \\
        \bottomrule
    \end{tabular}
    \begin{tablenotes}\urlstyle{same}
        \item[1] \textbf{Bold}, \underline{underline}: best, second-best AA within each block.
        \item[2] All methods receive the benchmark's scans in order, each with its ground-truth pose; where a method needs timestamps, we generate them at the scan rate.
        \item[3] \textbf{Online}: methods label each scan as it arrives, without later scans. \textbf{Offline}: methods may use all scans before labeling. Ours offline labels each scan after the final map is accumulated.
        \item[4] Removert, ERASOR, OctoMap, DUFOMap and Dynablox use the benchmark's configurations. Fang et al. is its released offline removal module. STATIC-LIO and CC-MLS are their removal modules alone. These three use their authors' parameters, one set for all sensors, no baseline was tuned by us.
        \item[$\dagger$] MapMOS uses its released weights in its ``Volumetric Belief, No Delay'' mode. KITTI 00 and 05 are in its training set, so it is not ranked there.
    \end{tablenotes}
    \end{threeparttable}%
    }
\end{table}

\begin{figure}[!t]
    \centering
    \includegraphics[width=1.0\linewidth, trim=0 4.8bp 0 1.6bp, clip]{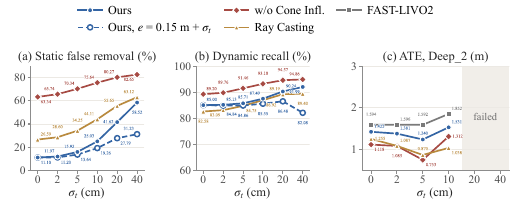}
    \caption{
        Gaussian noise on every estimated pose at five levels, each a pair $(\sigma_t, \sigma_r)$ = (2\,cm, 0.05$^\circ$), (5\,cm, 0.1$^\circ$), (10\,cm, 0.2$^\circ$), (20\,cm, 0.4$^\circ$), (40\,cm, 0.8$^\circ$);
        the axes show $\sigma_t$, and $\sigma_r$ grows with it.
        (a)--(b)~On the four sequences of Table~\ref{tab:point_level}: the share of static points wrongly removed (a) and of dynamic points removed (b), counted over all scans of a sequence and averaged over the four sequences.
        (c)~ATE on UrbanNav Deep\_2 in LIO mode.
        }
    \label{fig:pose_noise}
\end{figure}

\looseness=-1
Fig.~\ref{fig:pose_noise} tests the coupling between pose and map by adding Gaussian noise to every estimated pose before Cone Casting carves the Occupancy Map.
Although this noise is independent from scan to scan, unlike the odometry's own error, it is a reasonable setting for testing the robustness of the whole system to pose error.
At the point level, the noise mainly costs static points: the share of static points wrongly removed grows monotonically with increasing noise $\sigma_t$ (translation) and $\sigma_r$ (rotation), while dynamic points are still removed.
In odometry, the error barely changes up to 5\,cm, but starts to deteriorate at 10\,cm, and all methods fail at 20\,cm.
The pose error the system tolerates is therefore set by the estimator, not by the carving, but the instability of the ``w/o Cone Infl.'' can be revealed as its ATE grows faster than the others at 10\,cm.
The inflation distance $e$ is a fixed constant, letting it grow with the noise (dashed) removes fewer static points at large noise, but also fewer dynamic ones.

\subsection{Runtime Analysis}
\begin{figure}[!t]
    \centering
    \includegraphics[width=1.0\linewidth]{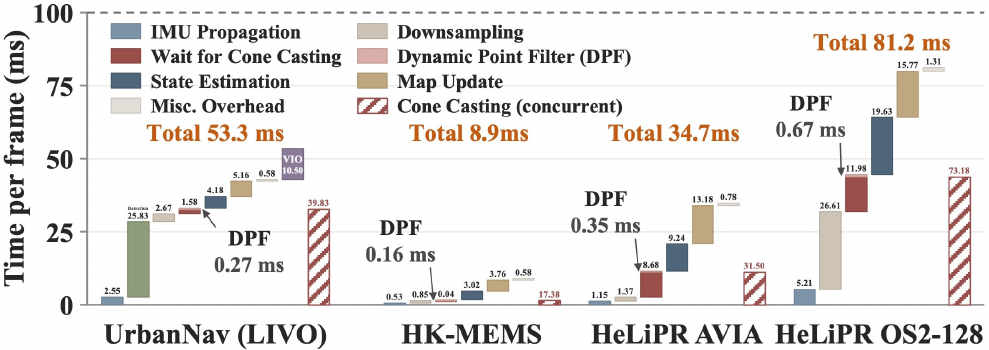}
    \caption{Average per-frame runtime of our system in LIO mode, and on UrbanNav in LIVO mode.
    Cone Casting integrates the previous scan until the current scan is ready for Dynamic Point Removal.
    Its red number is the job's whole time per scan in its own thread; its bar is aligned with the main thread but not drawn to scale.
    The job runs between scans, so only the wait adds to the frame.
    The detector runs in its own thread.
    }
    \label{fig:runtime}
\end{figure}
Fig.~\ref{fig:runtime} breaks down the per-frame cost of our system on a Ryzen 9 5900XT CPU and an RTX 4090 GPU, averaged per dataset: 53.3\,ms on UrbanNav in LIVO mode (21.0\,ms in LIO mode), 8.9\,ms on HK-MEMS, 34.7\,ms on HeLiPR AVIA and 81.2\,ms on HeLiPR OS2-128.
Cone Casting runs on the GPU concurrently with LIO threads on the CPU.

\section{CONCLUSION}
This paper proposes Cone-LIO, an LIO system that operates robustly in dynamic urban environments.
Its Splatting-Casting-Splatting Cone Casting identifies more dynamic points than Ray Casting while maintaining real-time performance, and its Cone Inflation prevents the over-deletion of static points under noise and pose errors, keeping the system stable.
The quantitative results show that our method is among the most accurate of the compared methods and applies to different LiDAR types and platforms in urban environments.

A limitation of Cone Casting is penetrable structure such as vegetation.
A beam's cone can be partly blocked by leaves and still return a measurement from the background, which our Hit Disk cannot represent.
Falsely identified free space in such scenarios may lead to over-deletion of static foliage points.
Xiao et al. \cite{Xiao2015} handle such scenarios with a point-to-triangle distance check, and an equivalent complement to Cone Casting is left for future work.

Moreover, the ablation suggests that aggressive filtering also removes static but noisy points, yielding cleaner constraints and better accuracy, while deleting valid static points risks collapse; investigating this systematically may further improve odometry in dynamic environments.

\bibliographystyle{IEEEtran}
\let\oldthebibliography\thebibliography
\renewcommand{\thebibliography}[1]{%
  \oldthebibliography{#1}%
  \fontsize{7.5}{8}\selectfont
}
\bibliography{reference}

@IEEEtranBSTCTL{IEEEexample:BSTcontrol,
  CTLuse_url = "no",
  CTLuse_forced_etal = "yes",
  CTLmax_names_forced_etal = "3",
  CTLnames_show_etal = "1"
}

@article{UrbanNav,
  author = {Hsu, Li-Ta and Huang, Feng and Ng, Hoi-Fung and Zhang, Guohao and Zhong, Yihan and Bai,, Xiwei and Wen, Weisong},
  title = {Hong Kong UrbanNav: An Open-Source Multisensory Dataset for Benchmarking Urban Navigation Algorithms},
  volume = {70},
  number = {4},
  elocation-id = {navi.602},
  year = {2023},
  doi = {10.33012/navi.602},
  publisher = {Institute of Navigation},
  issn = {0028-1522},
  URL = {https://navi.ion.org/content/70/4/navi.602},
  eprint = {https://navi.ion.org/content/70/4/navi.602.full.pdf},
  journal = {NAVIGATION, J. Inst. Navig.}
}

@article{HeLiPR,
  author = {Jung, Minwoo and Yang, Wooseong and Lee, Dongjae and Gil, Hyeonjae and Kim, Giseop and Kim, Ayoung},
  title = {HeLiPR: Heterogeneous LiDAR dataset for inter-LiDAR place recognition under spatiotemporal variations},
  year = {2024},
  issue_date = {Oct 2024},
  publisher = {Sage Publications, Inc.},
  address = {USA},
  volume = {43},
  number = {12},
  issn = {0278-3649},
  url = {https://doi.org/10.1177/02783649241242136},
  doi = {10.1177/02783649241242136},
  journal = {Int. J. Robot. Res.},
  month = oct,
  pages = {1867–1883},
  numpages = {17}
}

@article{AEOS,
  title = {{AEOS: Active Environment-aware Optimal Scanning Control for UAV LiDAR-Inertial Odometry in Complex Scenes}},
  journal = {ISPRS J. Photogramm. Remote Sens.},
  volume = {232},
  pages = {476-491},
  year = {2026},
  issn = {0924-2716},
  doi = {https://doi.org/10.1016/j.isprsjprs.2026.01.006},
  url = {https://www.sciencedirect.com/science/article/pii/S0924271626000067},
  author = {Jianping Li and Xinhang Xu and Zhongyuan Liu and Shenghai Yuan and Muqing Cao and Lihua Xie}
}

@ARTICLE{FAST-LIO2,
  author = {Xu, Wei and Cai, Yixi and He, Dongjiao and Lin, Jiarong and Zhang, Fu},
  journal = {IEEE Trans. Robot.},
  title = {FAST-LIO2: Fast Direct LiDAR-Inertial Odometry},
  year = {2022},
  volume = {38},
  number = {4},
  pages = {2053-2073},
  doi = {10.1109/TRO.2022.3141876}
}

@ARTICLE{fast_livo2,
  author = {Zheng, Chunran and Xu, Wei and Zou, Zuhao and Hua, Tong and Yuan, Chongjian and He, Dongjiao and Zhou, Bingyang and Liu, Zheng and Lin, Jiarong and Zhu, Fangcheng and Ren, Yunfan and Wang, Rong and Meng, Fanle and Zhang, Fu},
  journal = {IEEE Trans. Robot.},
  title = {FAST-LIVO2: Fast, Direct LiDAR–Inertial–Visual Odometry},
  year = {2025},
  volume = {41},
  number = {},
  pages = {326-346},
  doi = {10.1109/TRO.2024.3502198}
}

@ARTICLE{dyn_VINS,
  author = {Liu, Jianheng and Li, Xuanfu and Liu, Yueqian and Chen, Haoyao},
  journal = {IEEE Robot. Autom. Lett.},
  title = {RGB-D Inertial Odometry for a Resource-Restricted Robot in Dynamic Environments},
  year = {2022},
  volume = {7},
  number = {4},
  pages = {9573-9580},
  doi = {10.1109/LRA.2022.3191193}
}

@inproceedings{DS-SLAM,
  author = {Yu, Chao and Liu, Zuxin and Liu, Xin-Jun and Xie, Fugui and Yang, Yi and Wei, Qi and Fei, Qiao},
  title = {DS-SLAM: A Semantic Visual SLAM towards Dynamic Environments},
  year = {2018},
  url = {https://doi.org/10.1109/IROS.2018.8593691},
  doi = {10.1109/IROS.2018.8593691},
  booktitle = {Proc. IEEE/RSJ Int. Conf. Intell. Robots Syst. (IROS)},
  pages = {1168–1174},
  numpages = {7},
  location = {Madrid, Spain}
}

@ARTICLE{Dyna-SLAM,
  author = {Bescos, Berta and Fácil, José M. and Civera, Javier and Neira, José},
  journal = {IEEE Robot. Autom. Lett.},
  title = {DynaSLAM: Tracking, Mapping, and Inpainting in Dynamic Scenes},
  year = {2018},
  volume = {3},
  number = {4},
  pages = {4076-4083},
  doi = {10.1109/LRA.2018.2860039}
}

@article{MapMOS,
  author = {B. Mersch and T. Guadagnino and X. Chen and I. Vizzo and J. Behley and C. Stachniss},
  title = {{Building Volumetric Beliefs for Dynamic Environments Exploiting Map-Based Moving Object Segmentation}},
  journal = {IEEE Robot. Autom. Lett.},
  volume = {8},
  number = {8},
  pages = {5180--5187},
  year = {2023},
  issn = {2377-3766},
  doi = {10.1109/LRA.2023.3292583},
  codeurl = {https://github.com/PRBonn/MapMOS}
}

@Article{M-Detector,
  author = {Wu, Huajie
and Li, Yihang
and Xu, Wei
and Kong, Fanze
and Zhang, Fu},
  title = {Moving event detection from LiDAR point streams},
  journal = {Nat. Commun.},
  year = {2024},
  month = {Jan},
  day = {06},
  volume = {15},
  number = {1},
  pages = {345},
  issn = {2041-1723},
  doi = {10.1038/s41467-023-44554-8},
  url = {https://doi.org/10.1038/s41467-023-44554-8}
}

@INPROCEEDINGS{lidar_uav_object_detection,
  author = {NT, Sanju Kumar and Singh, Chandra Has and Rajalakshmi, P},
  booktitle = {Proc. Int. Conf. Robot. Autom. Sci. (ICRAS)},
  title = {LiDAR Based Real Time Fast Object Detection and Tracking on UAV Using VoxelNet},
  year = {2025},
  volume = {},
  number = {},
  pages = {1-6},
  doi = {10.1109/ICRAS65818.2025.11108927}
}

@INPROCEEDINGS{MF-MOS,
  author = {Cheng, Jintao and Zeng, Kang and Huang, Zhuoxu and Tang, Xiaoyu and Wu, Jin and Zhang, Chengxi and Chen, Xieyuanli and Fan, Rui},
  booktitle = {Proc. IEEE Int. Conf. Robot. Autom. (ICRA)},
  title = {MF-MOS: A Motion-Focused Model for Moving Object Segmentation},
  year = {2024},
  volume = {},
  number = {},
  pages = {12499-12505},
  doi = {10.1109/ICRA57147.2024.10611400}
}

@ARTICLE{CV-MOS,
  author = {Tang, Xiaoyu and Chen, Zeyu and Cheng, Jintao and Chen, Xieyuanli and Wu, Jin and Xue, Bohuan},
  journal = {IEEE Trans. Instrum. Meas.},
  title = {CV-MOS: A Cross-View Model for Motion Segmentation},
  year = {2024},
  volume = {73},
  number = {},
  pages = {1-10},
  doi = {10.1109/TIM.2024.3458036}
}

@ARTICLE{StreamMOS,
  author = {Li, Zhiheng and Cui, Yubo and Zhong, Jiexi and Fang, Zheng},
  journal = {IEEE Robot. Autom. Lett.},
  title = {StreamMOS: Streaming Moving Object Segmentation With Multi-View Perception and Dual-Span Memory},
  year = {2025},
  volume = {10},
  number = {2},
  pages = {1146-1153},
  doi = {10.1109/LRA.2024.3518844}
}

@inproceedings{MambaMOS,
  title = {MambaMOS: LiDAR-based 3D Moving Object Segmentation with Motion-aware State Space Model},
  author = {Zeng, Kang and Shi, Hao and Lin, Jiacheng and Li, Siyu and Cheng, Jintao and Wang, Kaiwei and Li, Zhiyong and Yang, Kailun},
  booktitle = {Proc. ACM Int. Conf. Multimedia (MM)},
  year = {2024}
}

@article{dynamic-lio,
  title = {LiDAR-Inertial Odometry in Dynamic Driving Scenarios using Label Consistency Detection},
  author = {Yuan, Zikang and Wang, Xiaoxiang and Wu, jingying and Cheng, junda and Yang, Xin},
  journal = {arXiv preprint arXiv:2407.03590},
  year = {2024}
}

@article{STATIC-LIO,
  title = {{STATIC-LIO: A sliding window and terrain-assisted dynamic points removal LiDAR Inertial Odometry}},
  journal = {Inf. Fusion},
  volume = {121},
  pages = {103132},
  year = {2025},
  issn = {1566-2535},
  doi = {https://doi.org/10.1016/j.inffus.2025.103132},
  url = {https://www.sciencedirect.com/science/article/pii/S1566253525002052},
  author = {Xuzhe Duan and Qingwu Hu and Mingyao Ai and Pengcheng Zhao and Meng Wu and Jiayuan Li and Chao Xiong}
}

@ARTICLE{BTSA,
  author = {Chen, Zhiqiang and Le Gentil, Cedric and Lin, Fuling and Lu, Minghao and Qiao, Qiyuan and Xu, Bowen and Qi, Yuhua and Lu, Peng},
  journal = {IEEE Robot. Autom. Lett.},
  title = {Breaking the Static Assumption: A Dynamic-Aware LIO Framework via Spatio-Temporal Normal Analysis},
  year = {2025},
  volume = {10},
  number = {12},
  pages = {12636-12643},
  doi = {10.1109/LRA.2025.3623436}
}

@ARTICLE{Fang2024,
  author = {Fang, Yixin and Qian, Kun and Zhang, Yun and Shi, Tong and Yu, Hai},
  journal = {IEEE Trans. Geosci. Remote Sens.},
  title = {{Segmented Curved-Voxel Occupancy Descriptor for Dynamic-Aware LiDAR Odometry and Mapping}},
  year = {2024},
  volume = {62},
  number = {},
  pages = {1-16},
  doi = {10.1109/TGRS.2024.3361868}
}

@INPROCEEDINGS{mapless_dynamic_object_detection,
  author = {Yoon, David and Tang, Tim and Barfoot, Timothy},
  booktitle = {Proc. Conf. Comput. Robot Vis. (CRV)},
  title = {Mapless Online Detection of Dynamic Objects in 3D Lidar},
  year = {2019},
  volume = {},
  number = {},
  pages = {113-120},
  doi = {10.1109/CRV.2019.00023}
}

@article{RF-LIO,
  title = {RF-LIO: Removal-First Tightly-coupled Lidar Inertial Odometry in High Dynamic Environments},
  author = {Chenglong Qian and Zhaohong Xiang and Zhuoran Wu and Hong-Bin Sun},
  journal = {Proc. IEEE/RSJ Int. Conf. Intell. Robots Syst. (IROS)},
  year = {2021},
  pages = {4421-4428},
  url = {https://api.semanticscholar.org/CorpusID:245263806}
}

@article{CC-MLS,
  title = {{Clean and consistent MLS point clouds from the start: Moving-object removal coupled with LIDAR-inertial odometry for urban scenes}},
  journal = {ISPRS J. Photogramm. Remote Sens.},
  volume = {238},
  pages = {775-793},
  year = {2026},
  issn = {0924-2716},
  doi = {https://doi.org/10.1016/j.isprsjprs.2026.05.039},
  url = {https://www.sciencedirect.com/science/article/pii/S0924271626002868},
  author = {Shida Wang and Ville V. Lehtola and Hangbin Wu and George Vosselman}
}

@article{DUFOMap,
  author = {Duberg, Daniel and Zhang, Qingwen and Jia, MingKai and Jensfelt, Patric},
  journal = {IEEE Robot. Autom. Lett.},
  title = {{DUFOMap}: Efficient Dynamic Awareness Mapping},
  year = {2024},
  volume = {9},
  number = {6},
  pages = {1-8},
  doi = {10.1109/LRA.2024.3387658}
}

@article{Dynablox,
  author = {Schmid, Lukas and Andersson, Olov and Sulser, Aurelio and Pfreundschuh, Patrick and Siegwart, Roland},
  journal = {IEEE Robot. Autom. Lett.},
  title = {{Dynablox}: Real-Time Detection of Diverse Dynamic Objects in Complex Environments},
  year = {2023},
  volume = {8},
  number = {10},
  pages = {6259-6266},
  doi = {10.1109/LRA.2023.3305239}
}

@INPROCEEDINGS{Underwood2013,
  author = {Underwood, J. P. and Gillsjö, D. and Bailey, T. and Vlaskine, V.},
  booktitle = {Proc. IEEE Int. Conf. Robot. Autom. (ICRA)},
  title = {Explicit 3D change detection using ray-tracing in spherical coordinates},
  year = {2013},
  volume = {},
  number = {},
  pages = {4735-4741},
  doi = {10.1109/ICRA.2013.6631251}
}

@article{Xiao2013,
  author = {Xiao, Wen and Vallet, Bruno and Paparoditis, Nicolas},
  year = {2013},
  month = {10},
  pages = {331-336},
  title = {Change Detection in 3D Point Clouds Acquired by a Mobile Mapping System},
  volume = {II-5/W2},
  journal = {ISPRS Ann. Photogramm. Remote Sens. Spatial Inf. Sci.},
  doi = {10.5194/isprsannals-II-5-W2-331-2013}
}

@article{Xiao2015,
  title = {Street environment change detection from mobile laser scanning point clouds},
  journal = {ISPRS J. Photogramm. Remote Sens.},
  volume = {107},
  pages = {38-49},
  year = {2015},
  note = {Multitemporal remote sensing data analysis},
  issn = {0924-2716},
  doi = {https://doi.org/10.1016/j.isprsjprs.2015.04.011},
  url = {https://www.sciencedirect.com/science/article/pii/S0924271615001215},
  author = {Wen Xiao and Bruno Vallet and Mathieu Brédif and Nicolas Paparoditis}
}

@article{3D-DDA,
  author = {Amanatides, John and Woo, Andrew},
  year = {1987},
  month = {08},
  pages = {},
  title = {A Fast Voxel Traversal Algorithm for Ray Tracing},
  volume = {87},
  journal = {Proc. Eurographics}
}

@ARTICLE{OctoMap,
  author = {Armin Hornung and Kai M. Wurm and Maren Bennewitz and Cyrill
  Stachniss and Wolfram Burgard},
  title = {{OctoMap}: An Efficient Probabilistic {3D} Mapping Framework Based
  on Octrees},
  journal = {Auton. Robots},
  year = 2013,
  url = {https://octomap.github.io},
  doi = {10.1007/s10514-012-9321-0}
}

@article{UFOMap,
  author = {Daniel Duberg and Patric Jensfelt},
  journal = {IEEE Robot. Autom. Lett.},
  title = {{UFOMap}: An Efficient Probabilistic {3D} Mapping Framework That Embraces the Unknown},
  year = {2020},
  volume = {5},
  number = {4},
  pages = {6411-6418},
  doi = {10.1109/LRA.2020.3013861}
}

@software{yolo11_ultralytics,
  author = {Glenn Jocher and Jing Qiu},
  title = {Ultralytics YOLO11},
  version = {11.0.0},
  year = {2024},
  url = {https://github.com/ultralytics/ultralytics},
  howpublished = {\url{https://github.com/ultralytics/ultralytics}},
  orcid = {0000-0001-5950-6979, 0000-0003-3783-7069},
  license = {AGPL-3.0}
}

@InProceedings{SORT,
  author = {Bewley, Alex and Ge, Zongyuan and Ott, Lionel and Ramos, Fabio and Upcroft, Ben},
  booktitle = {Proc. IEEE Int. Conf. Image Process. (ICIP)},
  title = {Simple online and realtime tracking},
  year = {2016},
  pages = {3464-3468},
  doi = {10.1109/ICIP.2016.7533003}
}

@article{HK_MEMS_Dataset,
  author = {Ruan, Jianyuan and Zhang, Dan},
  title = {HK-MEMS, a Multi-Sensor Data Set With MEMS LiDAR on Degenerate and Dynamic Urban Scenarios},
  journal = {J. Field Robot.},
  volume = {43},
  number = {3},
  pages = {2159-2182},
  doi = {https://doi.org/10.1002/rob.70136},
  url = {https://onlinelibrary.wiley.com/doi/abs/10.1002/rob.70136},
  eprint = {https://onlinelibrary.wiley.com/doi/pdf/10.1002/rob.70136},
  year = {2026}
}

@inproceedings{M3DGR,
  author = {Zhang, Deteng and Zhang, Junjie and Sun, Yan and Li, Tao and Yin, Hao and Xie, Hongzhao and Yin, Jie},
  booktitle = {Proc. IEEE/RSJ Int. Conf. Intell. Robots Syst. (IROS)},
  title = {Towards Robust Sensor-Fusion Ground {SLAM}: A Comprehensive Benchmark and A Resilient Framework},
  year = {2025},
  pages = {8894-8901},
  doi = {10.1109/IROS60139.2025.11247507}
}

@misc{evo_tool,
  title = {evo: Python package for the evaluation of odometry and SLAM.},
  author = {Grupp, Michael},
  howpublished = {\url{https://github.com/MichaelGrupp/evo}},
  year = {2017}
}

@inproceedings{LIO-SAM,
  title = {LIO-SAM: Tightly-coupled Lidar Inertial Odometry via Smoothing and Mapping},
  author = {Shan, Tixiao and Englot, Brendan and Meyers, Drew and Wang, Wei and Ratti, Carlo and Rus Daniela},
  booktitle = {Proc. IEEE/RSJ Int. Conf. Intell. Robots Syst. (IROS)},
  pages = {5135-5142},
  year = {2020}
}

@article{KISS-ICP,
  author = {Vizzo, Ignacio and Guadagnino, Tiziano and Mersch, Benedikt and Wiesmann, Louis and Behley, Jens and Stachniss, Cyrill},
  title = {{KISS-ICP: In Defense of Point-to-Point ICP -- Simple, Accurate, and Robust Registration If Done the Right Way}},
  journal = {IEEE Robot. Autom. Lett.},
  pages = {1029--1036},
  doi = {10.1109/LRA.2023.3236571},
  volume = {8},
  number = {2},
  year = {2023},
  codeurl = {https://github.com/PRBonn/kiss-icp}
}

@inproceedings{DynamicMap,
  author = {Zhang, Qingwen and Duberg, Daniel and Geng, Ruoyu and Jia, Mingkai and Wang, Lujia and Jensfelt, Patric},
  booktitle = {Proc. IEEE Int. Conf. Intell. Transp. Syst. (ITSC)},
  title = {A Dynamic Points Removal Benchmark in Point Cloud Maps},
  year = {2023},
  pages = {608-614},
  doi = {10.1109/ITSC57777.2023.10422094}
}

@inproceedings{Removert,
  author = {Kim, Giseop and Kim, Ayoung},
  booktitle = {Proc. IEEE/RSJ Int. Conf. Intell. Robots Syst. (IROS)},
  title = {Remove, then Revert: Static Point Cloud Map Construction using Multiresolution Range Images},
  year = {2020},
  pages = {10758-10765},
  doi = {10.1109/IROS45743.2020.9340856}
}

@article{ERASOR,
  author = {Lim, Hyungtae and Hwang, Sungwon and Myung, Hyun},
  journal = {IEEE Robot. Autom. Lett.},
  title = {{ERASOR}: Egocentric Ratio of Pseudo Occupancy-Based Dynamic Object Removal for Static {3D} Point Cloud Map Building},
  year = {2021},
  volume = {6},
  number = {2},
  pages = {2272-2279},
  doi = {10.1109/LRA.2021.3061363}
}

\end{document}